\documentclass[11pt,a4paper]{article}

\usepackage[T1]{fontenc}
\usepackage[utf8]{inputenc}
\usepackage[sc]{mathpazo}
\usepackage{microtype}
\usepackage[raggedright]{titlesec}
\usepackage[margin=2.5cm]{geometry}

\usepackage{graphicx}
\usepackage{amsmath, amssymb, braket, multirow, tikz, subcaption}
\usetikzlibrary{calc, positioning}
\usepackage{booktabs}
\usepackage[font=small,labelfont=bf]{caption}
\usepackage{subcaption}
\usepackage[numbers,sort&compress]{natbib}
\usepackage[dvipsnames]{xcolor}
\usepackage[colorlinks,linkcolor=blue!60!black,citecolor=blue!60!black,urlcolor=blue!60!black]{hyperref}

\usepackage{booktabs}
\usepackage{siunitx}
\usepackage{calc}

\usepackage{fancyhdr}
\newcommand{\SIplateau}{Section~S1, Supporting Information}
\newcommand{\SIestimator}{Section~S2, Supporting Information}
\newcommand{\SIcounts}{Section~S3, Supporting Information}

\newcommand{\SIspectra}{Figure~S4, Supporting Information}

\newcommand{\imgW}{4.7cm}
\newcommand{\imgH}{4.7cm}
\newcommand{\bgap}{0.5cm}
\newcommand{\bpad}{0.15cm}
\newcommand{\capsep}{0.2cm}
\graphicspath{{./figures/}}

\title{Challenging the Limits of Reliable CNN Classification\\
for a Hidden Long-Range Order}

\author{
  Patrick Falk\textsuperscript{1,2},
  Christoph Räth\textsuperscript{3,2},
  Markus Lange\textsuperscript{1},
  Arne Raulf\textsuperscript{1}, and\\
  Michael~Andreas~Klatt\textsuperscript{1,3,2,$\ast$}
  \\[1.2ex]
  \parbox{0.9\textwidth}{\footnotesize
  \textsuperscript{1}German Aerospace Center (DLR), Institute for AI Safety and Security, Sankt Augustin \& Ulm, Germany;
  \textsuperscript{2}Department of Physics, Ludwig-Maximilians-Universit\"at M\"unchen, Schellingstr.~4, 80799 Munich, Germany;
  \textsuperscript{3}German Aerospace Center (DLR), Institute for Frontier Materials on Earth and in Space, Functional, Granular, and Composite Materials, 51170 Cologne, Germany;
  \textsuperscript{$\ast$}\href{mailto:michael.klatt@dlr.de}{michael.klatt@dlr.de}}}
\date{}

\begin{document}

\maketitle

\begin{abstract}
Hyperuniform materials represent an exotic state of matter that can
combine short-range disorder with a hidden long-range order, suppressing
density fluctuations as in perfect crystals. While this duality yields
exceptional physical properties, it poses a significant challenge for
convolutional neural networks (CNNs). This work demonstrates that the
reliance of CNNs on local receptive fields creates an inductive bias
that renders them ill-equipped to detect global correlations that do not
manifest as local structural changes. By tasking a vanilla CNN to
distinguish truly- from nearly-hyperuniform particle dispersions, it is
shown that accuracy degrades to chance level as local differences
vanish. This collapse reveals a critical blind spot of spatial
convolution: instead of guessing, the network bases its decisions on
features unrelated to hyperuniformity, a form of shortcut learning. To
overcome this limitation, a lightweight Fourier-based network is
implemented that explicitly captures long-range behavior and
consequently maintains near-ceiling accuracy even when structural
differences are reduced to single-pixel variations. These findings
highlight the necessity of prioritizing spectral representation over
model complexity for the reliable classification of materials with
hidden global order. They provide a direct link between learned AI
weights and physical laws, and they offer a benchmark for explainable AI
(XAI) in microstructured materials and beyond.

\end{abstract}

\section{Introduction}
\label{sec:intro}

The characterization of microstructures is fundamental to the
development of advanced functional materials, as structural morphology
directly dictates macroscopic physical behavior. The deterministic yet
complex relationship between geometry and physical
properties~\cite{torquato_random_2002, jeulin_morphological_2021,
ohser_3d_2009} makes microstructure analysis a primary candidate for
Artificial Intelligence (AI) applications. In recent years,
convolutional neural networks (CNNs) and their derivatives, such as
ResNet~\cite{he_deep_2016} and U-Net~\cite{ronneberger_u-net_2015}, have
become versatile tools for image recognition and classification tasks in
materials science. These architectures are widely employed to analyze
two-dimensional (2D) cross-sections, effectively translating complex
spatial patterns into predictive insights regarding material properties.

How such architectures perceive structure has a long prehistory in the
study of texture perception. In early studies, Julesz conjectured that
two textures can be discriminated at a glance, i.e., preattentively,
only if they differ in their second-order
statistics~\cite{julesz_visual_1962, julesz_textons_1981,
julesz_early_1991}. For a binary image, these are the ``dipole
statistics,'' the probability that both ends of a randomly placed needle
fall on the same phase. In the language of two-phase media, this is the
two-point probability function $S_2(\mathbf{r})$, which determines the
spectral density and hence whether a medium is hyperuniform. Julesz
later refined this view in his texton theory, in which preattentive
discrimination is driven by differences in the density of local features
such as elongated blobs, line terminators, and
crossings~\cite{julesz_textons_1981}, a point we return to in
Section~\ref{sec:outlook}.

\begin{figure}[t]
  \centering
  \begin{tikzpicture}[image/.style={draw=black, thick, inner sep=1pt, anchor=north west}, uppercap/.style={anchor=south, text width=\imgW, align=center, font=\small}, lowercap/.style={anchor=north, text width=\imgW, align=center, font=\small}]
  \node[image] (TL) at (0,0) {\includegraphics[width=\imgW, height=\imgH]{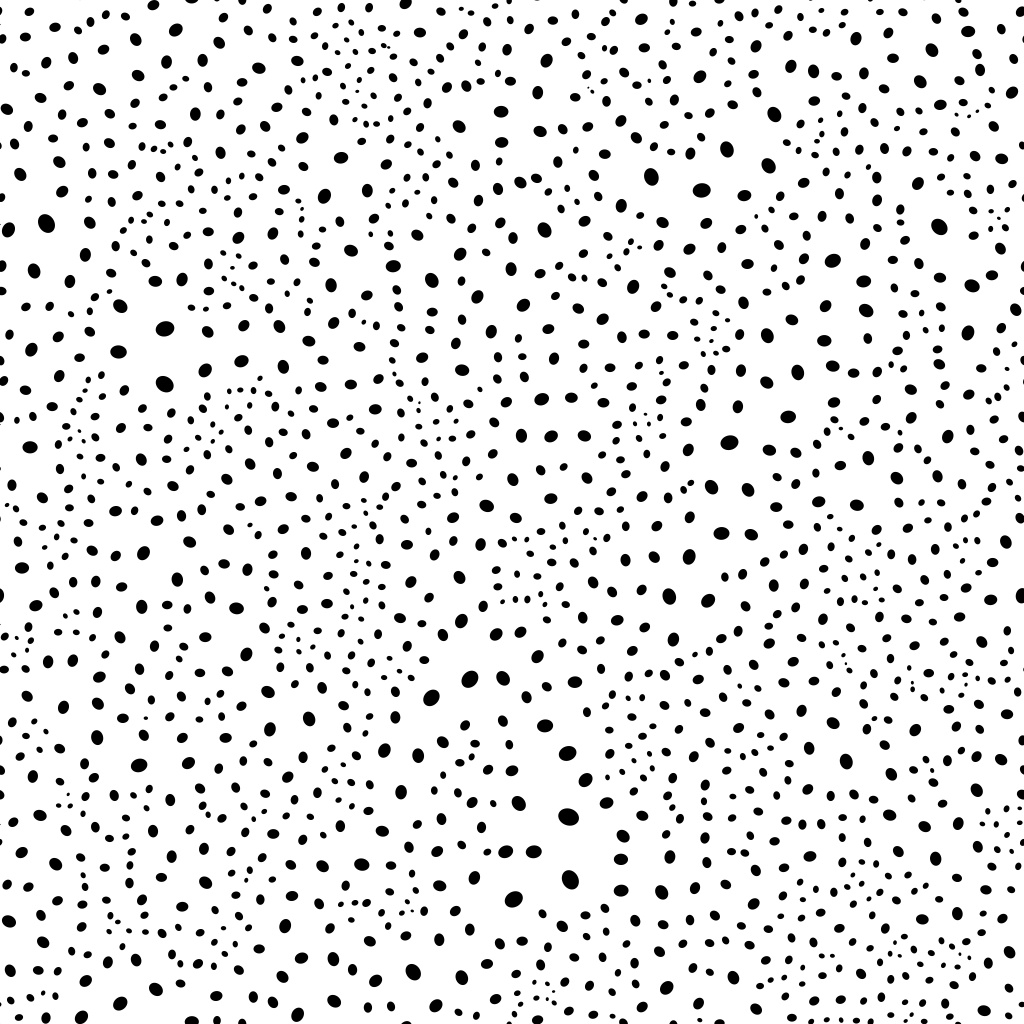}};
  \node[image] (TM) at (\imgW+\bgap,0) {\includegraphics[width=\imgW, height=\imgH]{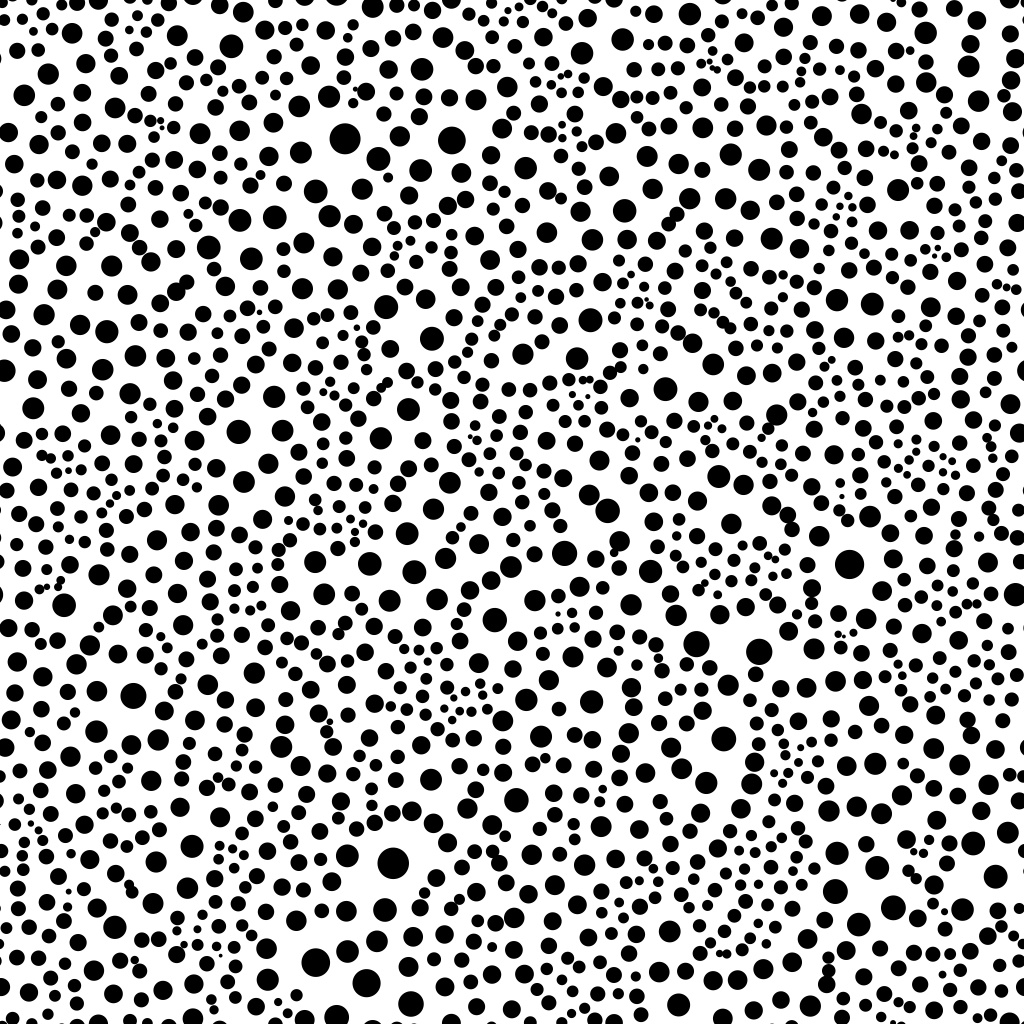}};
  \node[image] (TR) at (2*\imgW+2*\bgap,0) {\includegraphics[width=\imgW, height=\imgH]{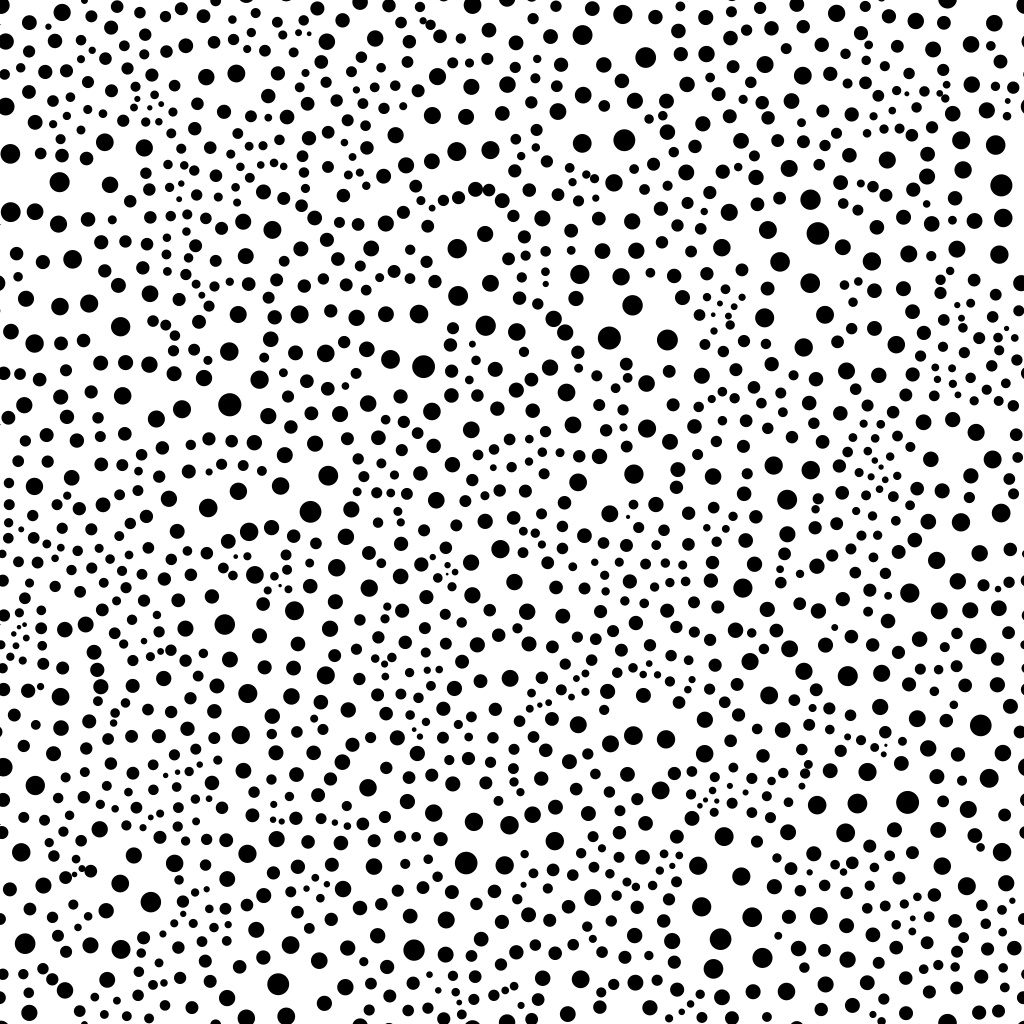}};
  \node[image] (BL) at (0,-\imgH-\bgap) {\includegraphics[width=\imgW, height=\imgH]{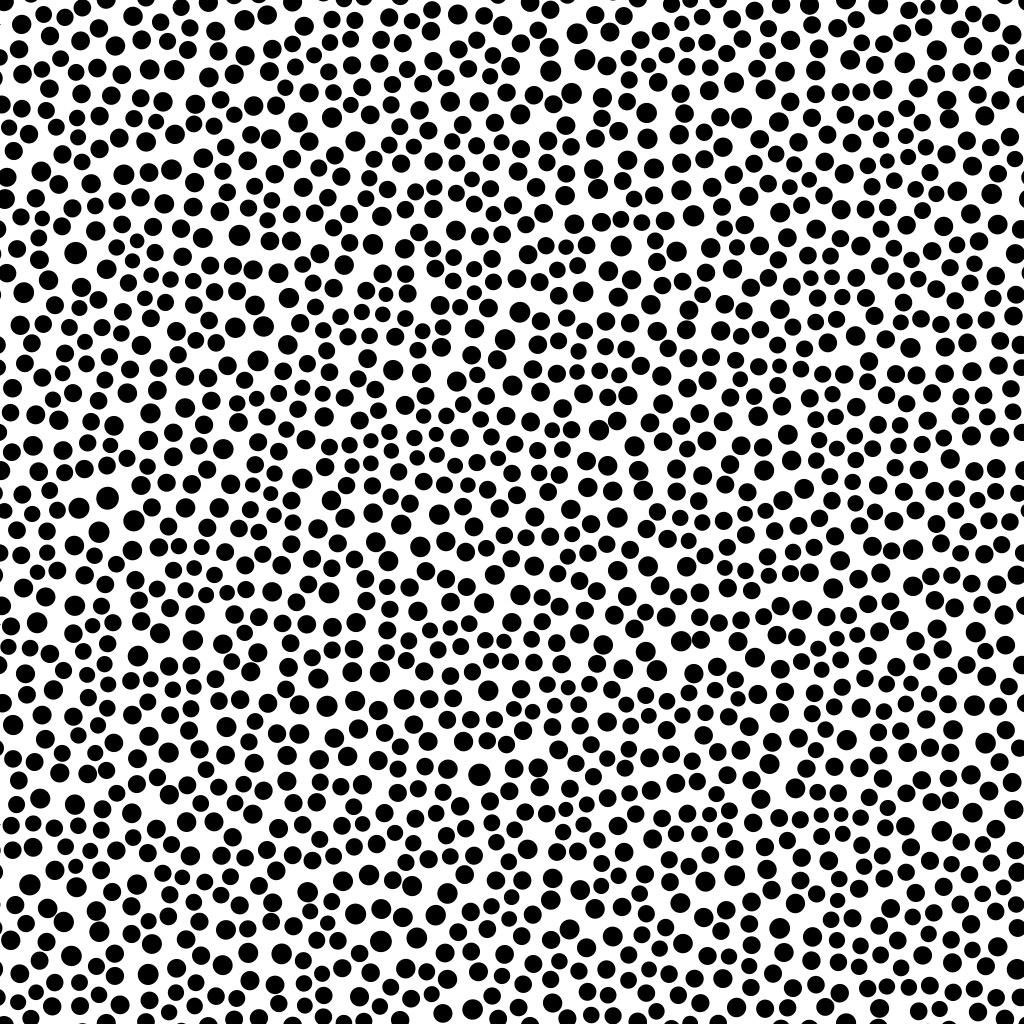}};
  \node[image] (BM) at (\imgW+\bgap,-\imgH-\bgap) {\includegraphics[width=\imgW, height=\imgH]{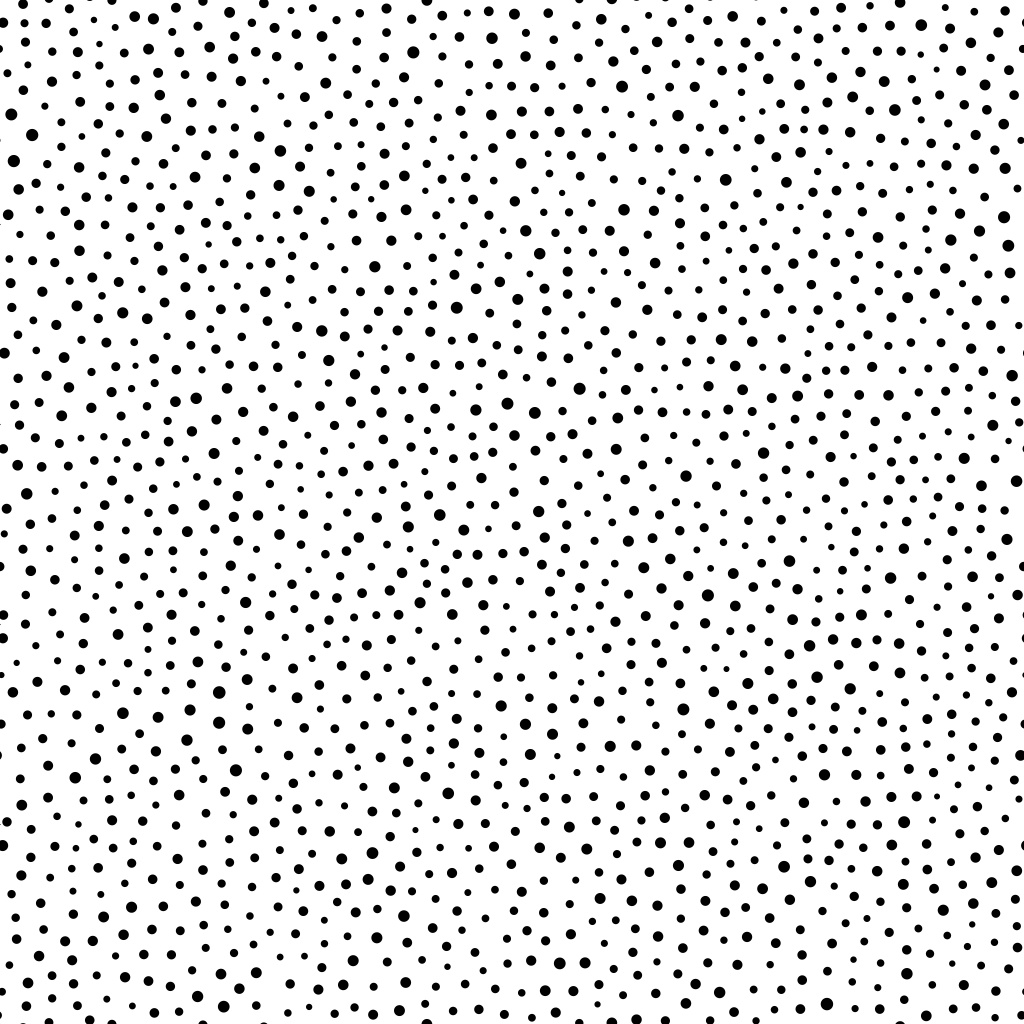}};
  \node[image] (BR) at (2*\imgW+2*\bgap,-\imgH-\bgap) {\includegraphics[width=\imgW, height=\imgH]{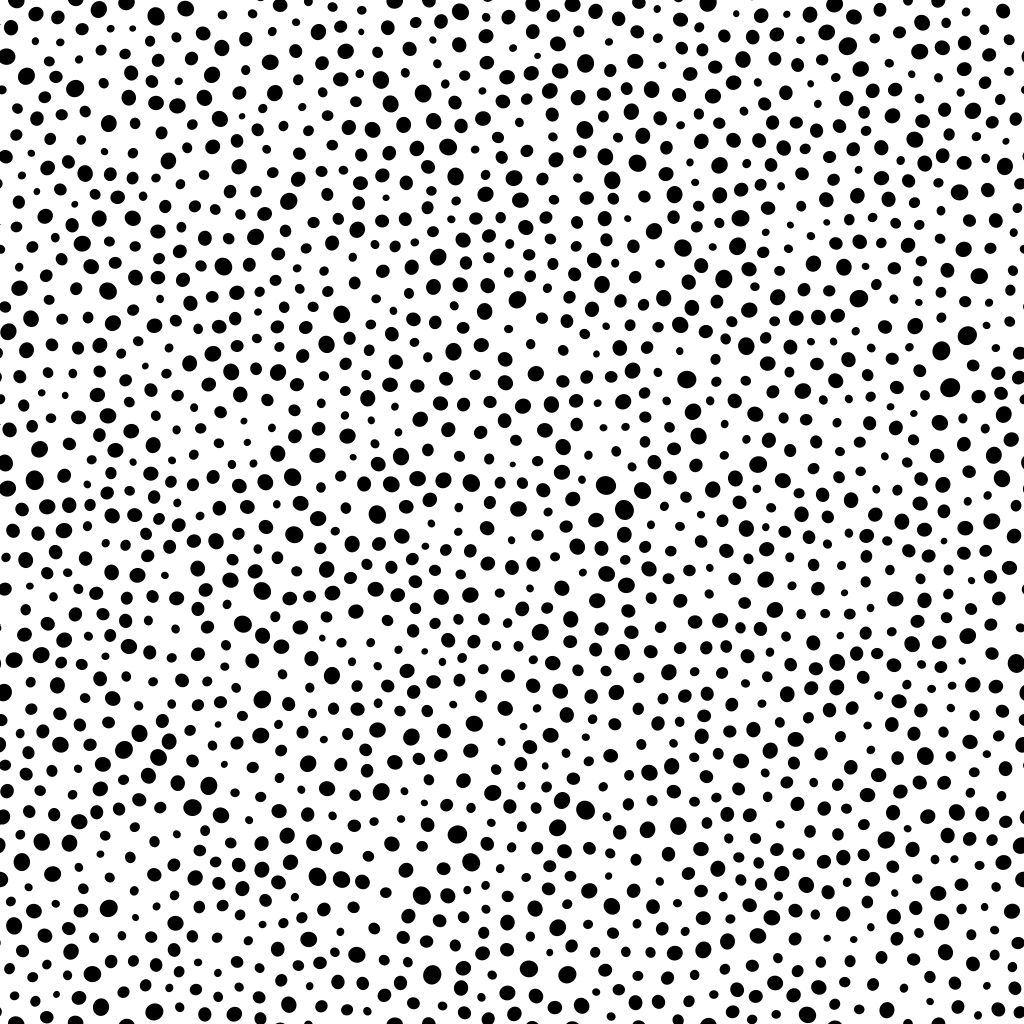}};

      \node[uppercap] at ($(TL.north)+(0,\capsep)$) {(a)};
      \node[uppercap] at ($(TM.north)+(0,\capsep)$) {(b)};
      \node[uppercap] at ($(TR.north)+(0,\capsep)$) {(c)};
      \node[lowercap] at ($(BL.south)+(0,-\capsep)$) {(d)};
      \node[lowercap] at ($(BM.south)+(0,-\capsep)$) {(e)};
      \node[lowercap] at ($(BR.south)+(0,-\capsep)$) {(f)};
      \node[rotate=90] at ($(TL.west)+(-2*\capsep,0)$) {\textbf{Ideal Gas}};
      \node[rotate=90] at ($(BL.west)+(-2*\capsep,0)$) {\textbf{Hard Disks}};
      \node[lowercap] at ($(TL.south)+(0,0.2*\capsep)$) {\textcolor{CornflowerBlue}{\scriptsize\textbf{Hyperuniform}}};
      \node[lowercap] at ($(TR.south)+(0,0.2*\capsep)$) {\textcolor{Orange}{\scriptsize\textbf{Non-Hyperuniform}}};

      \draw[CornflowerBlue, very thick, rounded corners=3pt] 
      (-\bpad+1pt,\bpad-1pt) --
      (2*\imgW+\bgap+\bpad+2pt,\bpad-1pt) --
      (2*\imgW+\bgap+\bpad+2pt,-\imgH-\bpad-2pt) --
      (\imgW+\bpad+2pt,-\imgH-\bpad-2pt) --
      (\imgW+\bpad+2pt,-2*\imgH-\bgap-\bpad-1pt) --
      (-\bpad+1pt,-2*\imgH-\bgap-\bpad-1pt) -- cycle;

      \draw[Orange, very thick, rounded corners=3pt]
      (2*\imgW+2*\bgap-\bpad+1pt,\bpad-1pt) --
      (3*\imgW+2*\bgap+\bpad+2pt,\bpad-1pt) --
      (3*\imgW+2*\bgap+\bpad+2pt,-2*\imgH-\bgap-\bpad-1pt) --
      (\imgW+\bgap-\bpad+1pt,-2*\imgH-\bgap-\bpad-1pt) --
      (\imgW+\bgap-\bpad+1pt,-\imgH-\bgap+\bpad-1pt) --
      (2*\imgW+2*\bgap-\bpad+1pt,-\imgH-\bgap+\bpad-1pt) -- cycle;
  \end{tikzpicture}
  \caption{Examples of our microstructures used for
  training, validation, and testing. The samples in the top row are
  constructed from an ideal gas, those in the bottom row from hard disks.
  In both cases, each point is decorated with a disk or a randomly
  oriented ellipse. The blue frame encloses the hyperuniform samples
  (a, b, d), the orange frame the non-hyperuniform samples (c, e, f).
  The difference can hardly be recognized by eye.}
  \label{samples}
\end{figure}

Image analysis followed a similar path from global statistics to local
nonlinear filters. Banks of Gabor filters followed by a nonlinearity and
local averaging became a standard tool for texture
segmentation~\cite{jain_unsupervised_1991, tuceryan_texture_1993},
textons reappeared as visual words in bag-of-features models, and CNNs
finally replaced hand-crafted filter banks with learned
ones~\cite{liu_bow_2019-1}. CNNs thus inherit the central assumption of
this line of work, namely that the relevant information resides in local
features; indeed, their decisions on natural images can often be
explained by local texture rather than global
shape~\cite{geirhos_imagenet-trained_2019, brendel_approximating_2019}.
Hyperuniformity poses the converse problem: it allows for hyperuniform
and non-hyperuniform patterns that differ in their second-order
statistics essentially only at small wavenumbers, while their local
texture is virtually indistinguishable, both to the human eye
(Figure~\ref{samples}) and, as we will show, to a CNN.

However, the rapid deployment of these deep learning models has outpaced
our understanding of their inner workings, leading to a critical gap in
interpretability. While CNNs are exceptionally powerful at extracting
hierarchical local features, they often operate as ``black boxes,''
making it difficult to determine whether a model is capturing genuine
physical laws or merely exploiting spurious local correlations. This
lack of transparency is particularly problematic when analyzing material
properties that emerge not from local motifs, but from long-range order.
For many standard material characteristics, the accuracy of a machine
learning (ML) model can be readily verified through visual inspection or
local structural calculations. Yet, for ``hidden'' orders, which are
defined by global correlations across large length scales, it is nearly
impossible to ensure that a standard CNN has captured the correct global
physics during training. This difficulty creates a risk of shortcut
learning~\cite{geirhos_shortcut_2020}: the network may achieve high
accuracy by exploiting local proxies rather than the underlying physical
principle. Such a ``Clever Hans''
predictor~\cite{lapuschkin_unmasking_2019} gives the right answers for
the wrong reasons, and its reliance on incorrect features can be
exploited, e.g., by targeted manipulations of the
input~\cite{szegedy_intriguing_2014, goodfellow_explaining_2015}.

A rigorous test case for this architectural limitation is
\textit{hyperuniformity}~\cite{torquato_local_2003,
torquato_hyperuniform_2018}. Disordered hyperuniform materials represent
an exotic state of matter that combines an amorphous, rotationally
invariant short-range structure, like in a liquid, with a hidden
long-range order that suppresses density fluctuations like in perfect
crystals. This duality endows these materials with near-optimal physical
properties across diverse domains, including enhanced electrical and
thermal conductivity, superior elastic moduli (stiffness), and optimized
fluid permeability~\cite{torquato_hyperuniform_2018,
chen_designing_2018, kim_effective_2023,vanoni_dynamical_2025-1}.
Furthermore, hyperuniformity has emerged as a paradigm in the design of
disordered photonic~\cite{yu_engineered_2021, dal_negro_waves_2021, vynck_light_2023, riganti_multiscale_2025} and phononic
materials~\cite{gkantzounis_hyperuniform_2017-2,
diego_hypersonic_2025-1, skolnick_large_2026}, enabling the
creation of microstructures that are disordered yet
transparent~\cite{leseur_high-density_2016, froufe-perez_band_2017,
klatt_transparency_2026, vanoni_effective_2026}, or that exhibit
isotropic band gaps~\cite{florescu_designer_2009, klatt_wave_2022,
steinegger_towards_2026}. Because the definition of hyperuniformity
resides in the global distribution of matter and not in any particular
local motif, it provides an ideal benchmark for probing the inductive
biases of modern AI.

This raises a fundamental question: can a standard CNN identify a hidden
long-range order between local disorder, or does its discriminative
power collapse when global properties are decoupled from local motifs?
If a network cannot differentiate between a hyperuniform and a
non-hyperuniform state when local features are nearly identical, its
reliability for evaluating large-scale material characteristics is
fundamentally limited. Conversely, we hypothesize that providing the
network with spectral information will bridge this gap: the Fourier
magnitudes explicitly encode the long-wavelength behavior that defines
hyperuniformity, while the Fourier phases, which carry higher-order
information, are included as an additional feature for later
generalizations.

In this work, we quantify the limits of CNNs in detecting
hyperuniformity using a realistic model of two-dimensional
microstructured metamaterials, see Figure~\ref{samples}, which are directly realizable via
top-down construction~\cite{kim_new_2019}. We systematically vary the
underlying geometries to ensure a diverse dataset for robust
generalization and to maintain a non-trivial classification task. We
generate a synthetic dataset of $1024 \times 1024$ grayscale images of
particle dispersions with periodic boundary conditions. Hyperuniform
patterns are produced via Voronoi tessellation~\cite{okabe_spatial_2000,
chiu_stochastic_2013}, and controlled ``noise'' is introduced by
slightly varying particle radii. This radius variation destroys the
global hyperuniform order while leaving the local visual appearance
virtually unchanged. Specifically, a reduction in the magnitude of this
variation shifts the onset of long-wavelength fluctuations to larger
length scales and increases their quantitative suppression. Notably,
this construction is favorable for a CNN: since every particle occupies
a fixed fraction of its Voronoi cell, hyperuniformity follows from a
local rule, and a sufficiently precise local analysis could, in
principle, detect its violation. In general, however, hyperuniformity
cannot be certified locally, and we expect other hyperuniform systems to
be even harder for a CNN. While the universal approximation
theorem~\cite{cybenko_approximation_1989, hornik_multilayer_1989}
suggests that a sufficiently large network can represent any continuous
function, we evaluate the performance of CNNs under practical resource
constraints to determine the actual inductive bias of the architecture.
By incrementally reducing the radius variation, we demonstrate that CNN
accuracy degrades to chance level at approximately 10\% variation.

This collapse follows a clear pattern. As long as the radius variation
is large, the CNN reliably detects the difference, presumably through
local proxies that accompany the loss of hyperuniformity. Once the
differences are essentially confined to large length scales, the CNN
becomes blind to them. Yet it does not simply guess: at chance-level
accuracy, the network still makes deterministic decisions based on
features that are unrelated to hyperuniformity, such as the volume
fraction or the type of the underlying point pattern, so that its
accuracy on some subsets of the data is close to zero. This behavior
shows how difficult it can be to ensure that a standard CNN learns the
correct structural features when the target property is a global
characteristic.

To overcome this limitation, we implement a lightweight Fourier-based
network based on a frequency-domain approach with learnable filters
\cite{stuchi_frequency-domain_2024}. In this architecture, images are
transformed into the spectral domain, where the Fourier magnitudes and
phases are aggregated over concentric square shells around the origin
and then weighted by a learnable spectral mask. We demonstrate that this
approach is computationally more efficient in training (with about half the number
of parameters, so that it can be trained on a laptop, whereas the CNN
requires a high-performance computing cluster) and, importantly, that it
is significantly more robust, maintaining near-perfect accuracy even at
10\% radius variation, a regime where the CNN fails entirely. Finally,
we employ t-distributed Stochastic Neighbor Embedding (t-SNE)
visualizations and mask analysis to interpret the network's
decision-making process. We find that the Fourier network not only
resolves global hyperuniformity but also captures local properties, with
its learnable filters autonomously focusing on small wavenumbers.

Our setup serves as a test case for what a CNN actually sees, helping to
distinguish between the learning of local and global features. A central
finding of this work is that a lightweight, spectral architecture with
significantly reduced computational requirements outperforms the generic
deep learning approach. This demonstrates that the choice of data
representation is more critical to model performance than the sheer
complexity of the architecture. This superiority stems from the fact
that the two-point correlation information encoded in the Fourier
amplitude provides a robust measure of structure, which is sufficient to
characterize pair-wise interacting particles in thermal equilibrium as
well as Gaussian random fields. For general disordered systems, a more
refined structural characterization is provided by the higher-order
information encoded in the Fourier phases. Our results provide a direct
link between the AI's internal weights and the physical definition of
hyperuniformity, offering a promising pathway for explainable AI (XAI)
in the study of microstructured materials.

In short, a standard CNN detects strong distortions, which change both
local and global features. Once the changes are essentially confined to
large length scales, it becomes blind to them, even though our model
favors local feature extraction. The CNN then does not guess, but bases
its decisions on the wrong features. A lightweight Fourier network, in
contrast, remains reliable, because the spectral representation turns
the hidden global order into an explicit local feature.

We begin, in Section~\ref{sec:methods}, by establishing the
methodological framework, detailing the theoretical preliminaries of
hyperuniformity and the synthesis of the benchmark dataset, as well as
the CNN architecture. Section~\ref{sec:cnn} provides a diagnostic
analysis of the blind spot in spatial convolution, exploring the
architectural limitations of CNNs and the emergence of shortcut
learning. In Section~\ref{sec:fourier}, we define the Fourier-based
network and demonstrate the superiority of spectral representation over
model complexity. Section~\ref{sec:comparison} presents a comparative
evaluation of performance and computational cost.
Finally,
Section~\ref{sec:outlook} concludes the study and discusses future
perspectives, including the extension to Vision Transformers.

\section{Methodological Framework}
\label{sec:methods}

We begin with a brief introduction to the concept of hyperuniformity and
its characterizations in real and Fourier space, focusing on two-phase
media, whose rasterized versions are the grayscale images studied here.
These theoretical preliminaries allow us to first define our datasets
(comprising hyperuniform and non-hyperuniform microstructures) and to
then provide the details of our vanilla CNN architectures.

\subsection{Hyperuniformity as a hidden long-range order}
\label{sec:hyperuniformity}

The discovery of quasicrystals~\cite{shechtman_metallic_1984,
levine_quasicrystals_1984}, which exhibit long-range orientational order
without translational periodicity, challenged the traditional dichotomy
between ordered crystals and disordered liquids. It raises the broader
question whether a material can be isotropic like a liquid but
homogeneous like a crystal, i.e., with large-scale density fluctuations
suppressed as in a lattice.

While disordered systems such as liquids are uniform on average, their
density fluctuations are not suppressed on large scales. Specifically,
the variance of the mass contained in a large observation window grows
like the window volume. This behavior stands in stark contrast to
perfect crystals, where long-range order suppresses density
fluctuations, so that the variance grows more slowly than the window
volume.

In 2003, Salvatore Torquato and Frank Stillinger introduced the term
\textit{hyperuniformity} for a class of systems that bridge this
gap~\cite{torquato_local_2003}. A system is hyperuniform if the variance
of the mass in an observation window grows more slowly than the window
volume~\cite{gabrielli_glass-like_2002, torquato_local_2003,
ghosh_fluctuations_2017, torquato_hyperuniform_2018,
lotz_persistence_2026}. This definition includes all perfect
crystals~\cite{torquato_local_2003, bjorklund_hyperuniformity_2024} and
most quasicrystals~\cite{zachary_hyperuniformity_2009,
oguz_hyperuniformity_2017, bjorklund_hyperuniformity_2024}. Remarkably,
hyperuniformity also encompasses a broad range of disordered systems
with no underlying lattice or conventional long-range order, including
systems whose pair correlations decay exponentially
fast~\cite{torquato_local_2003, torquato_hyperuniform_2018}. Since its
introduction, the concept of hyperuniformity has spurred the discovery
of an increasing number of hyperuniform systems in
physics~\cite{donev_unexpected_2005, torquato_hyperuniform_2018,
lei_nonequilibrium_2019, klatt_universal_2019-1,
rissone_long-range_2021, dal_negro_waves_2021, backofen_nonequilibrium_2024},
mathematics~\cite{ghosh_fluctuations_2017, ghosh_generalized_2018,
klatt_hyperuniform_2020, lachieze-rey_hyperuniformity_2024,
bjorklund_hyperuniformity_2024}, biology~\cite{jiao_avian_2014}, and
materials science and design~\cite{florescu_designer_2009,
leseur_high-density_2016, gorsky_engineered_2019, salvalaglio_hyperuniform_2020,
zheng_disordered_2020, yu_engineered_2021, piechulla_tailored_2021,
klatt_wave_2022, gallego_hole-based_2025, riganti_multiscale_2025}.

These systems demonstrate that conventional long-range order is not a
prerequisite for suppressed large-scale fluctuations. Hyperuniformity
can thus be thought of as a hidden long-range order, and disordered
hyperuniform systems have been proposed as a distinct state of
matter~\cite{torquato_hyperuniform_2018}. This perspective offers new
insights into the structural and functional design of complex materials.

The concept was first formulated for point patterns, in terms of the
number of points in an observation window~\cite{torquato_local_2003}. It
has since been generalized step by step to (i)~two-phase media, such as
dispersions of particles in a
matrix~\cite{zachary_hyperuniformity_2009}, (ii)~random scalar and
vector fields~\cite{torquato_hyperuniformity_2016, ma_random_2017}, and
(iii)~weighted particle systems~\cite{torquato_hyperuniformity_2026} as
well as general complex random measures~\cite{lotz_persistence_2026}.

In this work, we consider two-phase media, in which every point of space
belongs either to a particle or to the surrounding matrix. Such a medium
is described by the indicator function $I(\mathbf{r})$ of the particle
phase, which equals 1 inside the particles and 0 outside; its mean $\phi
= \langle I(\mathbf{r}) \rangle$, where $\langle\,\cdot\,\rangle$
denotes the ensemble average, is the volume fraction of the particles.
Our images are rasterized versions of such media: the gray value of a
pixel is the fraction of its area that is covered by particles, so that
only pixels at particle boundaries take intermediate gray values.
Because this averaging over pixels is a linear operation, the theory of
two-phase media carries over to the images, as discussed at the end of
this section; in general, grayscale images are covered by the theory of
hyperuniform random fields~\cite{torquato_hyperuniformity_2016,
ma_random_2017, torquato_hyperuniformity_2026}. We assume that the media
are ergodic, so that spatial averages over a single large sample
approximate ensemble averages, and statistically isotropic. We formulate
all definitions for a general dimension $d$, but our data are
two-dimensional ($d = 2$), and all lengths are measured in pixels.

Consider an observation window $W$, i.e., a convex region of volume
$|W|$ that is placed at a random position, like a ball or a square (as
for the receptive field in a CNN). The volume of the particle phase
inside the window, $V(W) = \int_W I(\mathbf{r})\, \mathrm{d}\mathbf{r}$,
fluctuates around its mean $\phi |W|$ with the variance $\sigma^2(W) =
\langle V(W)^2 \rangle - \phi^2 |W|^2$. For typical disordered media,
this variance grows like the window volume, in the same way as the
variance of a sum of independent samples grows like the sample size. A
medium is hyperuniform if its variance grows more slowly than the window
volume:
\begin{equation}
  \lim_{|W| \to \infty} \frac{\sigma^2(W)}{|W|} = 0 ,
  \label{eq:hu-real}
\end{equation}
where the window grows in all directions while keeping its shape.

The spatial correlations of the medium are described by the
autocovariance function $\chi_V(\mathbf{r}) = \langle I(\mathbf{x})\,
I(\mathbf{x}+\mathbf{r}) \rangle - \phi^2$. For a two-phase medium, the
first term is the probability that two points separated by $\mathbf{r}$
both lie inside particles. The Fourier transform of the autocovariance
function is the spectral density
\begin{equation}
  \tilde{\chi}_V(\mathbf{k}) = \int_{\mathbb{R}^d} \chi_V(\mathbf{r})\,
  \mathrm{e}^{-\mathrm{i} \mathbf{k} \cdot \mathbf{r}}\, \mathrm{d}\mathbf{r} ,
  \label{eq:spectral-density}
\end{equation}
which is nonnegative. It is the power spectrum of the medium: it
specifies the fluctuations of $I$ for wave vectors $\mathbf{k}$, where
the wavenumber $|\mathbf{k}|$ corresponds to the wavelength
$2\pi/|\mathbf{k}|$. In terms of the spectral density, a medium is
hyperuniform if
\begin{equation}
  \lim_{|\mathbf{k}| \to 0} \tilde{\chi}_V(\mathbf{k}) = 0 ,
  \label{eq:hu-fourier}
\end{equation}
i.e., if its fluctuations are completely suppressed in the limit of
long wavelengths~\cite{zachary_hyperuniformity_2009,
torquato_hyperuniform_2018}. For an integrable autocovariance function
$\chi_V$, the two conditions coincide, since
\begin{equation}
  \tilde{\chi}_V(\mathbf{0})
  = \int_{\mathbb{R}^d} \chi_V(\mathbf{r})\, \mathrm{d}\mathbf{r}
  = \lim_{|W| \to \infty} \frac{\sigma^2(W)}{|W|} .
  \label{eq:sumrule}
\end{equation}
Hence, hyperuniformity amounts to a sum rule: the positive correlations
at short distances must be compensated exactly by negative correlations
at larger distances.

Hyperuniformity is defined in the limit of infinitely large observation
windows, whereas each of our samples is a finite periodic image of side
length $L$. Such an image gives access to the spectral density only at
the wave vectors $\mathbf{k} = 2\pi \mathbf{n}/L$ with $\mathbf{n} \in
\mathbb{Z}^d \setminus \{\mathbf{0}\}$, so any decision based on a
single image is a statistical one. At these wave vectors, the spectral
density is estimated by the squared modulus of the discrete Fourier
transform of the image; see \SIestimator.

Whether a medium is hyperuniform is decided by how its mass is
distributed on large scales, not by the positions of its particles
alone. If each particle is assigned a volume proportional to the volume
of its cell in a tessellation of space, the resulting medium is
hyperuniform even if the pattern of the particle centers is
not~\cite{gabrielli_tilings_2008, kim_new_2019, kim_methodology_2019,
torquato_hyperuniformity_2026, klatt_invariant_2025}; our hyperuniform
samples are constructed in this way. Hyperuniformity is, moreover,
robust against operations that only move mass locally. Transporting mass
over distances with sufficiently light tails preserves hyperuniformity
under mild conditions~\cite{gabrielli_point_2004, kim_effect_2018,
klatt_invariant_2025, lotz_persistence_2026}, and a linear filter with
an integrable kernel $K$ merely multiplies the spectral density by
$|\tilde{K}(\mathbf{k})|^2$, which leaves its zero at the origin intact.
The averaging over pixels in our images is an operation of this kind. In
contrast, operations that change the mass locally and independently
generically destroy hyperuniformity, however small the changes are:
independent additive noise, independent errors in the volumes of the
particles, and pointwise nonlinear maps of the gray values, such as
thresholding or a gamma correction, each add a positive contribution to
the spectral density at the origin, as do point
defects~\cite{kim_effect_2018}. This asymmetry guides the design of our
datasets.

\subsection{Dataset synthesis}
\label{sec:dataset}

For the data generation as well as the network training and all other
purposes we utilize Python version 3.12.2. The training images are 2D
grayscale images of two-phase media generated from point patterns inside
of a $1024 \times 1024$ pixel simulation box. The comparably large image
resolution is needed in this case to ensure fair conditions for
detecting even small sub-pixel differences while keeping the simulation
box large enough for long scale properties to take effect. 

We start from two qualitatively different types of point patterns. The
first model, which we call ``hard disks'', consists of the centers of
non-overlapping disks of radius $r = 10.24$ pixels generated by random sequential
addition (RSA) close to saturation~\cite{torquato_random_2002, chiu_stochastic_2013}: disks
are placed one after another at uniformly random positions in the
simulation box, and a disk is accepted only if it does not overlap any
previously placed disk~\cite{zhang_precise_2013}.
The second model, which we call ``ideal gas'', is a mixed
binomial point process~\cite{last_lectures_2017}: given their number,
the points are independent and uniformly distributed in the simulation
box, and the number of points follows a binomial distribution with
parameters $n = 1761$ and $p = 0.9404$. We choose these parameters such
that the mean and variance of the number of points (approximately 1656.4
and 98.8, respectively) match those of the number of disks in the
hard-disk model, as estimated from 5000 independent RSA realizations.
Hence, both models have approximately the same mean and variance of the
point count, but they differ in their local structure: the disks exclude
each other, whereas the points of the ideal gas do not interact. A
neighbor list~\cite{torquato_random_2002} is used for our
calculations and proper inclusion of periodic boundary conditions. 

Next, the space is divided using a Voronoi
tessellation~\cite{okabe_spatial_2000, chiu_stochastic_2013,
klatt_universal_2019-1} such that each particle (an ellipse for nonzero
eccentricity) has its own Voronoi cell. The individual particle radii
are now scaled in order for the particle area to reach a fixed fraction
of their respective Voronoi cell area, thereby ensuring a global order
and creating a hyperuniform phase~\cite{kim_new_2019}.
Within its cell, each particle is centered either at the point of the
underlying pattern that generates the cell (``Voronoi center'') or at
the mean of the vertices of the cell (``vertex center''). The resulting
medium is hyperuniform for either
placement~\cite{kim_methodology_2019}.
As the exact
shape of this phase does not impact the hyperuniform property as long as
its area stays the same, we can introduce an eccentricity parameter $e$.
Thus, by scaling the ellipse's minor and major axes accordingly to
preserve their area, we get a variety of ellipses for more diverse
samples. Note that ``hard disks'' refers to the initial RSA point pattern.
By adding slight random variations to each of these carefully selected
radii the hyperuniformity is immediately destroyed, no matter how small
the variation. In this way, synthetic datasets are created to have
precise and reliable boundaries between both cases and represent a
realistic model for future material designs. 

This construction is deliberately favorable for a CNN. Since every
particle occupies a fixed fraction of its Voronoi cell, hyperuniformity
follows from a local rule, and any radius variation violates this rule
locally, at every single particle. In principle, an architecture with
sufficient local precision could therefore detect the loss of
hyperuniformity without access to large length scales. Note, however,
that in general, hyperuniformity cannot be certified locally, because it
is a sum rule over all distances; see~Equation~\eqref{eq:sumrule}.

For hyperuniform systems without such a local rule, we therefore expect
the task to be even harder for a CNN. The failure reported below thus
does not stem from an adversarial choice of data, but occurs in a
setting that favors local feature extraction.

To generate non-hyperuniform samples, we randomly vary the sizes of the
particles while preserving the global volume fraction of the respective
hyperuniform sample. Independently for each particle, we rescale its
area by a factor $1+\delta_{\phi}$, where $\delta_{\phi}$ is uniformly
distributed on $[-\max\delta_{\phi},\max\delta_{\phi}]$. Since
$\delta_{\phi}$ has mean zero, the expected total area of the particles,
and hence, up to overlaps, the expected volume fraction, remains
unchanged. The corresponding relative change of the radius, $\delta_R =
\sqrt{1+\delta_{\phi}}-1$, is not uniformly distributed:
the probability density of the radius ratio $1+\delta_R$ is
proportional to the ratio itself
on $[\sqrt{1-\max\delta_{\phi}},\sqrt{1+\max\delta_{\phi}}]$. In
particular, this range is asymmetric, and particles can shrink by more
than they can grow. We characterize the non-hyperuniform samples by the
maximal relative increase of the radius, $\max\delta_R =
\sqrt{1+\max\delta_{\phi}}-1$. For example, $\max\delta_R = 20\%$
corresponds to $\max\delta_{\phi} = 0.44$ and thus to relative changes
of the radius between $-25.2\%$ and $+20\%$. The condition
$\max\delta_{\phi} < 1$, which keeps all particle areas positive,
implies $\max\delta_R < \sqrt{2}-1 \approx 41.4\%$.

These independent size variations break the proportionality between the
volume of a particle and the volume of its cell and thereby destroy the
hyperuniformity of the medium, however small they are; see
Section~\ref{sec:hyperuniformity}. Neglecting overlaps, the spectral
density of the perturbed medium no longer vanishes at the origin but
takes the value
\begin{equation}
  \tilde{\chi}_V(\mathbf{0}) = \rho\, \phi^2\, \langle V^2 \rangle\, s^2 ,
  \qquad s^2 = \frac{(\max\delta_{\phi})^2}{3} ,
  \label{eq:plateau}
\end{equation}
where $\rho$ is the number density of the particles, $\langle V^2
\rangle$ the second moment of the volume of the Voronoi cells, and $s^2$
the variance of $\delta_{\phi}$; see \SIplateau. For small variations,
$s^2 \approx \tfrac{4}{3} (\max\delta_R)^2$, so that this value
decreases quadratically with the radius variation. 
The non-hyperuniform
samples are therefore nearly hyperuniform: for small variations, their
spectral density follows that of the hyperuniform samples down to a
crossover wavenumber and levels off at the plateau given by
Equation~\eqref{eq:plateau} below it. The radius variation thus tunes
the difficulty of the task in a physically transparent way: reducing it
lowers the plateau and shifts the difference between the two classes to
ever longer wavelengths.

Overlaps between particles reduce the volume fraction and could give the
network a simple cue that is unrelated to hyperuniformity. We therefore
check that the particles in our models do not overlap substantially. For
the ideal gas, whose points can lie arbitrarily close to each other,
this requires two restrictions: its particles are always placed at the
vertex center of their Voronoi cells, because a placement at the Voronoi
center would lead to too much overlap, and its volume fraction is
limited to $\phi = 0.3$, compared to $\phi = 0.4$ for hard disks.
In this way, the hyperuniform and non-hyperuniform samples are as
similar as possible apart from hyperuniformity itself, so that the
network cannot distinguish them by obvious differences in other
characteristics.

Besides the hyperuniformity label, the datasets differ in four
parameters: the point pattern with the placement of the particles (hard
disks with vertex-center or with Voronoi-center placement, ideal gas
with vertex-center placement), the volume fraction ($\phi = 0.1$, 0.2,
0.3, and, for hard disks only, 0.4), the eccentricity ($e = 0$, 0.2,
0.4, and 0.6), and the maximal radius variation ($\max\delta_R = 0$ for
the hyperuniform samples and 1\%, 5\%, 10\%, 15\%, 20\%, 25\%, 30\%, and
40\% for the non-hyperuniform ones). These $11 \times 4 \times 9 = 396$
combinations, each with 100 samples for training, for validation, and
for testing, give a total of 1188 datasets.
Figure~\ref{samples} shows a selection: (a)~$\phi = 0.1$, $e = 0.6$;
(b)~$\phi = 0.3$, $e = 0$; (c)~$\phi = 0.2$, $e = 0$,
$\max\delta_R = 10\%$; (d)~$\phi = 0.4$, $e = 0.2$; (e)~$\phi = 0.1$,
$e = 0$, $\max\delta_R = 20\%$; (f)~$\phi = 0.2$, $e = 0.4$,
$\max\delta_R = 30\%$. The particles are placed at the Voronoi center in
(d) and at the vertex center in all other panels. Each network is trained for a single
value of $\max\delta_R$ on 4000 samples, which are drawn at random in
equal numbers from the hyperuniform and from the non-hyperuniform
datasets with this radius variation, such that all 44 parameter
combinations of each class are represented.
The values in these datasets are
stored as double-precision
(64-bit) floating-point numbers, about 1\,TB in total, in
the HDF5 binary dataset format.
High precision is necessary to avoid rounding errors that destroy
hyperuniformity as described above. The images are rendered with
antialiasing, so that each pixel stores the fraction of its area that is
covered by particles. This averaging over pixels moves mass by less than
one pixel and preserves hyperuniformity. The training split is used to
fit the network weights, the validation split for early stopping and
hyperparameter optimization, and the testing split, which is used
neither for training nor for model selection, for all reported
accuracies. No data augmentation is applied during training, and the
images enter the CNN without any preprocessing; the Fourier network only
adds the Fourier transform described in Section~\ref{sec:fourier}. This
choice is deliberate, because hyperuniformity, unlike most image labels,
is not invariant under all common augmentations.

\subsection{CNN architecture}
\label{sec:cnn-arch}

\begin{figure}[t]
  \centering
  \includegraphics[width=\linewidth]{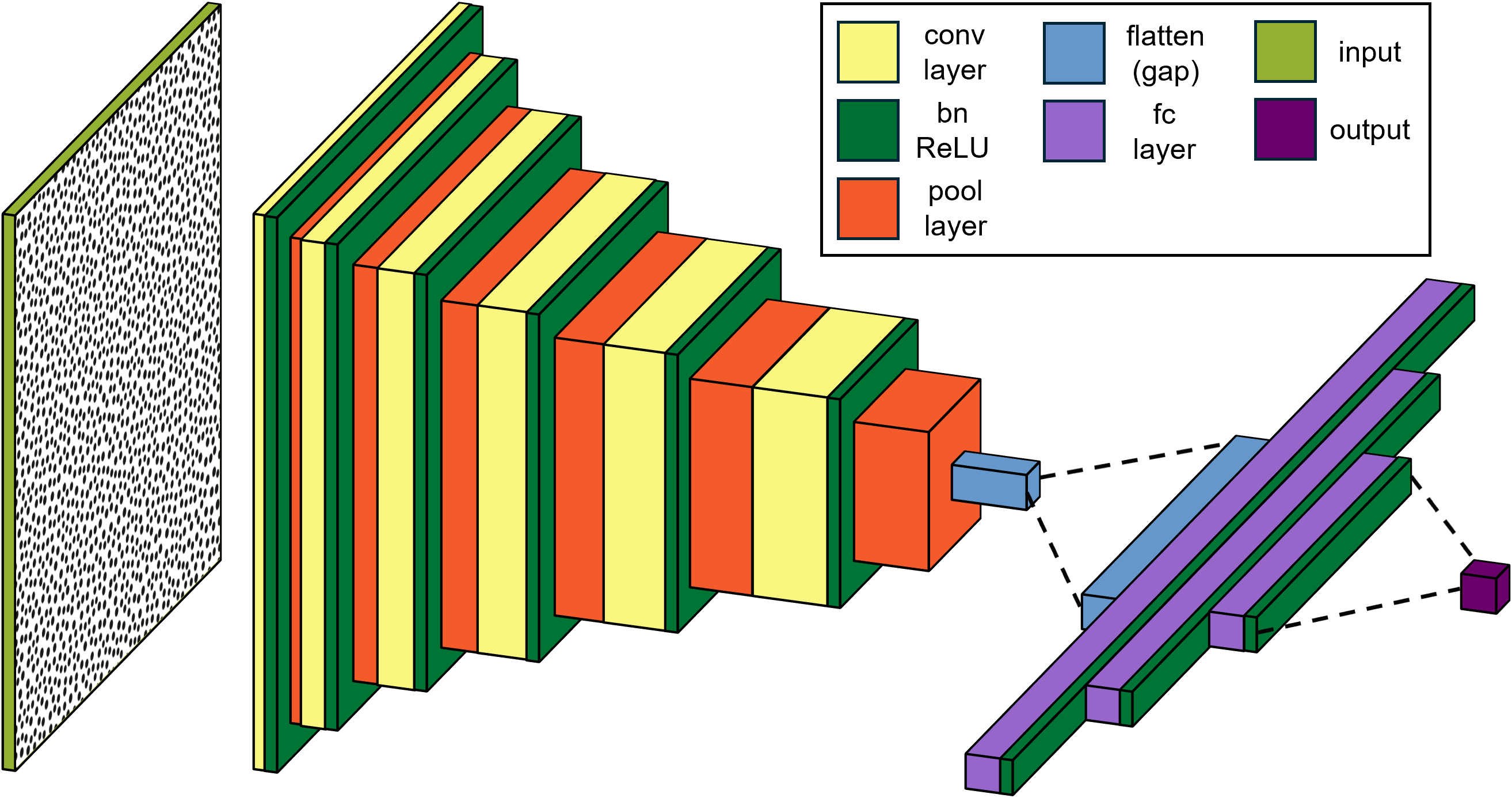}
  \caption{Schematic of the CNN architecture: six blocks, each with a
  convolutional layer (conv), batch normalization (bn) with ReLU
  activation, and average pooling (pool), followed by global average
  pooling (gap) and three hidden fully-connected (fc) layers.}
  \label{fig:cnn-arch}
\end{figure}

For the first investigation we take a look at a vanilla CNN
architecture, as this classic method is already widely used, well known
and well-established for the prediction of image properties. A standard
CNN also provides a cleaner baseline for the later discussed comparison
between real-space and Fourier-space because of its simple structure
compared to more advanced CNN-based models, like
ResNet~\cite{he_deep_2016} or DenseNet~\cite{huang_densely_2017}. As its
outputs are invariant to translations and distortions in the input
images, local features are extracted via sliding kernels and later
merged in order to detect higher order features and thereby create local
receptive fields. By organizing convolutional layer units into feature
maps and introducing subsampling layers to reduce the image size and
sensitivity to small changes they effectively function as feature
detectors for all kinds of images
\cite{bishopPatternRecognitionMachine2006}. While newer architectures
like Vision Transformers (ViTs)~\cite{dosovitskiy_image_2021} attempt to
capture global dependencies via self-attention, they often require
significantly more data and remain equally opaque in their
decision-making process. 

A modular structure allows for easier adjustments and hyperparameter
optimization using the Optuna library~\cite{akiba_optuna_2019}. Here,
mostly critical structure model parameters, like the number of filters,
layers, and neurons, the kernel size, and the learning rate are
optimized multiple times for radius variations down to $\max\delta_R = 10\%$
and evaluated on the validation split of the data. The best architecture
achieved with reasonable time and resources is seen in
Figure~\ref{fig:cnn-arch} and has the following parameters: 6
convolutional layers and 4 fully-connected layers (three hidden
layers and the output layer) with [8, 16, 32, 64, 128,
256] filters and [1024, 512, 256, 1] nodes respectively, a batch size of
50 for training, validation, and testing, and kernel sizes of [7, 7, 5,
5, 3, 3] for each convolutional layer respectively. Training takes place
over 10 epochs with the Kaiming uniform weight
initializer~\cite{he_delving_2015} and the average pooling method. All
other adjustable hyperparameters not mentioned were not changed from
their default value from PyTorch~\cite{paszke_pytorch_2019}.
Additionally, circular padding, batch
normalization~\cite{ioffe_batch_2015} with exponential running
statistics, L1 and L2 regularization, and early stopping are
implemented. Global average pooling of the last convolutional layer is
further used to significantly reduce the number of weights carried to
the first fully-connected layer and subsequently improve the prediction
accuracy. For more efficient computations commonly used methods are
utilized, like PyTorch's just-in-time compilation and a convolutional
layer split into depthwise and pointwise
convolutions~\cite{chollet_xception_2017}.

Accounting for all weights and biases the convolutional layers contain
48,786 parameters while the fully-connected layers contribute 923,137
parameters to give a total of 971,923 trainable parameters for this
vanilla CNN. This optimized CNN produces acceptable results at
reasonable computational cost.

\section{Diagnosing the blind spot of spatial convolution} 
\label{sec:cnn}

\begin{figure}[t!]
    \centering
    \subfloat[$\max\delta_R = 40\%$]{%
    \includegraphics[width=0.32\textwidth]{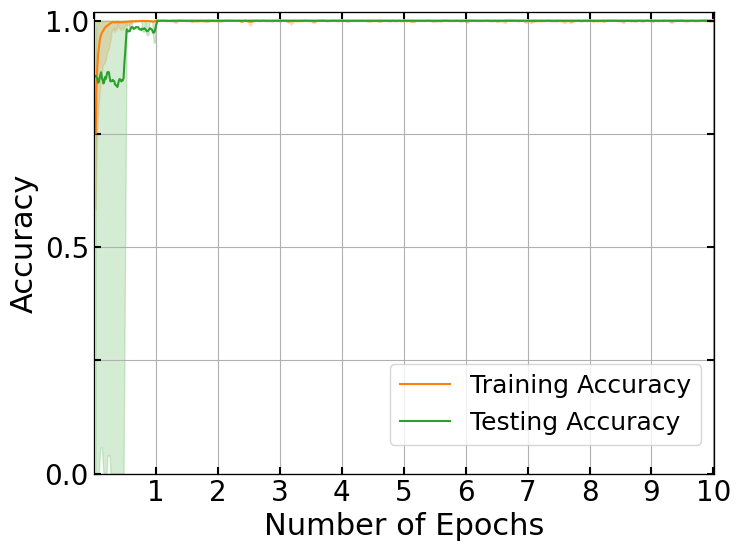}}\hfill
    \subfloat[$\max\delta_R = 20\%$]{%
    \includegraphics[width=0.32\textwidth]{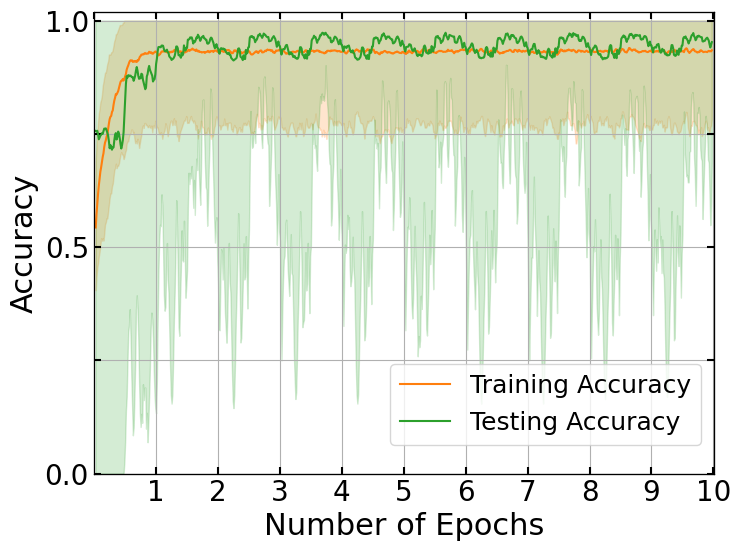}}\hfill
    \subfloat[$\max\delta_R = 10\%$]{%
    \includegraphics[width=0.32\textwidth]{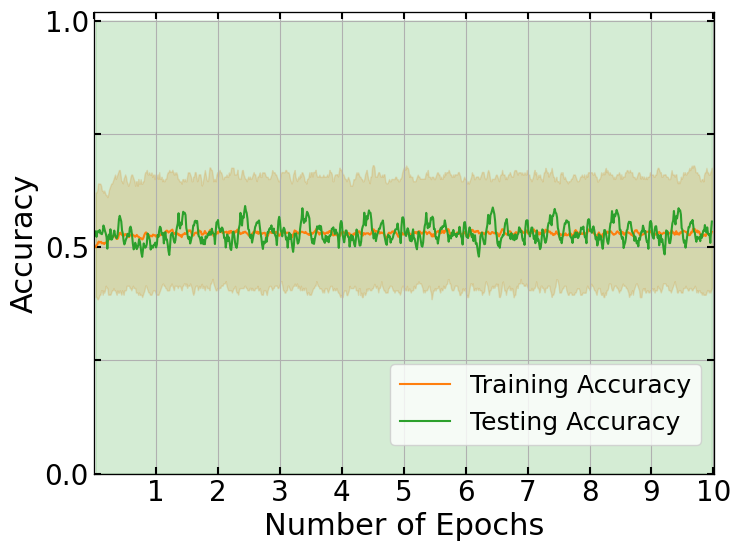}}
    \caption{Training (orange) and testing (green) accuracy of the CNN for
    three maximal radius variations $\max\delta_R$. Solid lines show the
    mean over 100 independent training runs, shaded areas the range
    between the 5th and 95th percentiles of the accuracies per batch. 
    All curves are smoothed with a moving average over four batches.
    At 10\%, the mean remains at chance level, while single batches range
    from 0 to 1.}
    \label{cnn-acc}
\end{figure}

Figure~\ref{cnn-acc} shows the performance of our optimized CNN for
three different radius variations. The curves show the mean training and
testing accuracy over 100 independent training runs, which differ in the
random initialization and in the random selection and order of the
training samples; the shaded areas indicate the range between the 5th
and 95th percentiles, which is asymmetric around the mean, especially
close to 100\% accuracy. The testing accuracy is calculated for each
batch epoch-wise after the training for the respective epoch is done.
The results for all radius variations are
shown in Figure~S1 and listed in Tables~S2 and S3, Supporting
Information.
As we start increasing the prediction difficulty by
decreasing the variation, the vanilla CNN still makes very accurate
predictions up until a radius variation of 20\%. Starting at this point,
some initializations fail to converge to an accuracy above 80\% while
others still reach 100\%. The spread increases even further for smaller
variations, reaching for 15\% variation from perfect training to no
learning at all, which can be attributed to increasingly sensitive
initial conditions. At 10\% variation, the mean accuracy of the CNN
finally drops to chance level. However, this chance-level accuracy does
not mean that the network guesses randomly; instead, it bases its
decisions on features that are unrelated to hyperuniformity as we show
below in our embedding analysis.

A first indication of this shortcut learning can be found in the
percentiles of the testing accuracies, which we plot in
Figure~\ref{cnn-acc} for each single batch (instead of one mean value per
epoch as usual). This choice allows us to show the wide range of
differing predictions depending on the respective datasets, which is
especially apparent for 10\% variations, where the shaded percentile
area covers the whole plot, ranging from 0\% up to 100\% accuracy. This
wrong labeling is no simple assignment of always ``hyperuniform'' or
``non-hyperuniform'' because batches are not shuffled during testing and
hence the test is first applied to the hyperuniform and then to the
non-hyperuniform samples (and the percentiles do not follow this change
of labels).

The receptive field of a neuron in a CNN is the region of the input
image that can influence its activation. Following Araujo \emph{et
al.}~\cite{araujo_computing_2019}, let $R_\ell$ denote the side length
(in input pixels) of the receptive field of a neuron in layer~$\ell$ and
$S_\ell$ the cumulative stride of layer~$\ell$ with respect to the
input, with $R_0 = S_0 = 1$. A layer with kernel size $K_\ell$ and
stride $s_\ell$ enlarges the receptive field according to
\[
  R_\ell = R_{\ell-1} + (K_\ell - 1)\, S_{\ell-1}, \qquad S_\ell = S_{\ell-1}\, s_\ell ,
\]
where each convolutional layer has stride $s_\ell = 1$ and each
$2\times2$ pooling layer has $K_\ell = 2$ and $s_\ell = 2$. The
receptive field thus grows linearly with the kernel sizes, weighted by
the cumulative stride, which doubles with every pooling layer. For our
architecture, a neuron in the last convolutional layer has a theoretical
receptive field of $194\times194$ pixels.

Not all pixels inside the theoretical receptive field contribute
equally: the gradient of a neuron's
activation with respect to the input decays approximately like a
Gaussian away from the center of the
field~\cite{luo_understanding_2016}. For the initialized network, we
determined the absolute value of this gradient numerically; for a neuron
in our last convolutional layer, its standard deviation is about 41
pixels. The effective receptive field, taken as the disk within two
standard deviations of the center, thus has a diameter of about 162
pixels, i.e., 84\% of the side length of the theoretical receptive
field. Hence, each neuron ``sees'' about 59
particles in theory and 33 particles effectively.

\begin{figure}[t]
    \centering
    \includegraphics[width=0.7\linewidth]{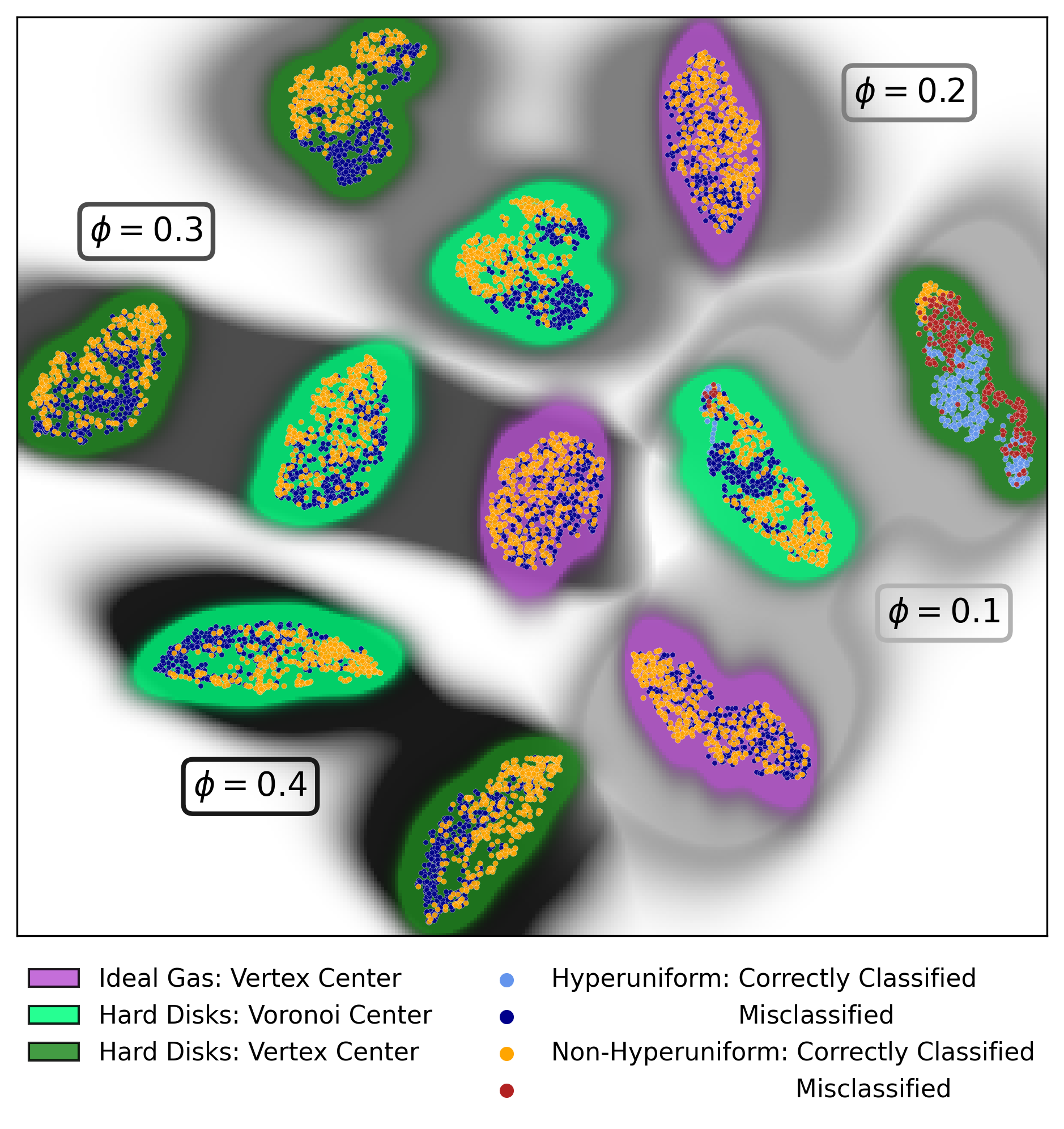}
    \caption{t-SNE embedding of the activations of the first
    hidden layer of the CNN for $\max\delta_R = 10\%$.
    Each point represents one sample. Its color encodes the true label and
    the prediction of the network; see legend. The network assigns the same
    label to almost all samples of a cluster, irrespective of their true
    labels: in the run shown it labels a single cluster as hyperuniform and
    almost all other clusters as non-hyperuniform, thus its decisions follow
    nuisance parameters of the datasets, rather than hyperuniformity.}
    \label{cnn-tsne}
\end{figure}

The last pooling layer formally extends the receptive field to
$226\times226$ pixels, which grows to $1186\times1186$ pixels after
global average pooling and thus covers the entire periodic image.
However, it only averages the local features over all positions: the CNN
evaluates a function of spatial averages of local features, each with
the effective receptive field given above.

This structure leaves two routes to detect the loss of hyperuniformity.
First, each radius variation violates the local rule of our construction
at a single particle, but for small variations this deviation falls
below one pixel; see Section~\ref{sec:comparison}. Second, the variations
accumulate on large length scales: uncorrelated variations of the
particle areas add a contribution to the variance of the local volume
that grows like the window volume $|W|$, whereas for our hyperuniform
samples the variance grows only like the surface area of the window. The
contrast between the two classes therefore increases linearly with the
side length of the window, but the CNN can exploit it only up to the
size of its effective receptive field. Nevertheless, the spectral
density of the hyperuniform samples still shows the characteristic
suppression at small wavenumbers, which confirms that the information is
contained in the images; see \SIspectra.
    
To visualize and interpret what the network has learned, we use
t-distributed stochastic neighbor embedding
(t-SNE)~\cite{vandermaaten_visualizing_2008}. For each sample, we take
the activations of the first hidden layer of the CNN and embed
these high-dimensional vectors into two dimensions, such that samples
with similar activations lie close to each other. Each point thus
represents one sample and is labeled according to the dataset it
originates from. By color-coding these points with respect to the
dataset parameters the interpretability of the learned aspects is
further increased. The point color itself refers to the true label,
hyperuniform or non-hyperuniform, and varies in this color scheme
depending on the prediction by the model, correctly classified or
misclassified. The tighter color cloud surrounding the clusters is
associated with the point distribution, hard disk or ideal gas, and
particle placement inside each Voronoi cell, vertex center or Voronoi
center.

Clusters in this embedding hint at details which can be distinguished by
the network, i.e., materials properties in form of different dataset
parameters clearly separated in this embedding space. Thus without even
training on parameters other than hyperuniformity, the network notices
similarities and differences between the datasets and clusters points
from similar datasets together. Vertex center positioning, high
eccentricity values, different volume fractions and point pattern
distribution method are all recognized. 
    
Figure~\ref{cnn-tsne} shows what the CNN does instead at 10\% radius
variation. The network does not assign labels at random, but  classifies
only the hard-disk samples with vertex-center placement at $\phi = 0.1$
as hyperuniform and essentially all other samples as non-hyperuniform,
irrespective of their true labels. Because both labels are equally
frequent within each of these subsets, this deterministic rule yields
chance-level accuracy overall, while the accuracy on individual batches
ranges from nearly 0\% to nearly 100\%. Which rule the network adopts
appears to depend on the initialization. In each case, the network has
thus learned to separate nuisance parameters of the datasets, which are
clearly visible in the local structure, rather than the suppression of
long-wavelength density fluctuations that defines hyperuniformity.

We hypothesize that at larger radius variations, the CNN succeeds
through a local proxy of a similar kind, i.e., as a Clever Hans
predictor~\cite{lapuschkin_unmasking_2019}: for example, the variability
of particle sizes relative to their Voronoi cells, which is tied to
hyperuniformity in our construction but would not identify
hyperuniformity in other systems. As the variation decreases, such a
proxy falls below the pixel resolution, and its effect remains
detectable only through the accumulated density fluctuations on large
length scales, which lie beyond the reach of the local features of the
CNN. This reliance on local features also has implications for
robustness: such a network can, in principle, be fooled by modifications
that change the global structure while leaving the local appearance
intact.

\section{Fourier networks: spectral representation for global order detection} \label{sec:fourier}

\begin{figure}[t]
    \centering
    \includegraphics[width=\linewidth]{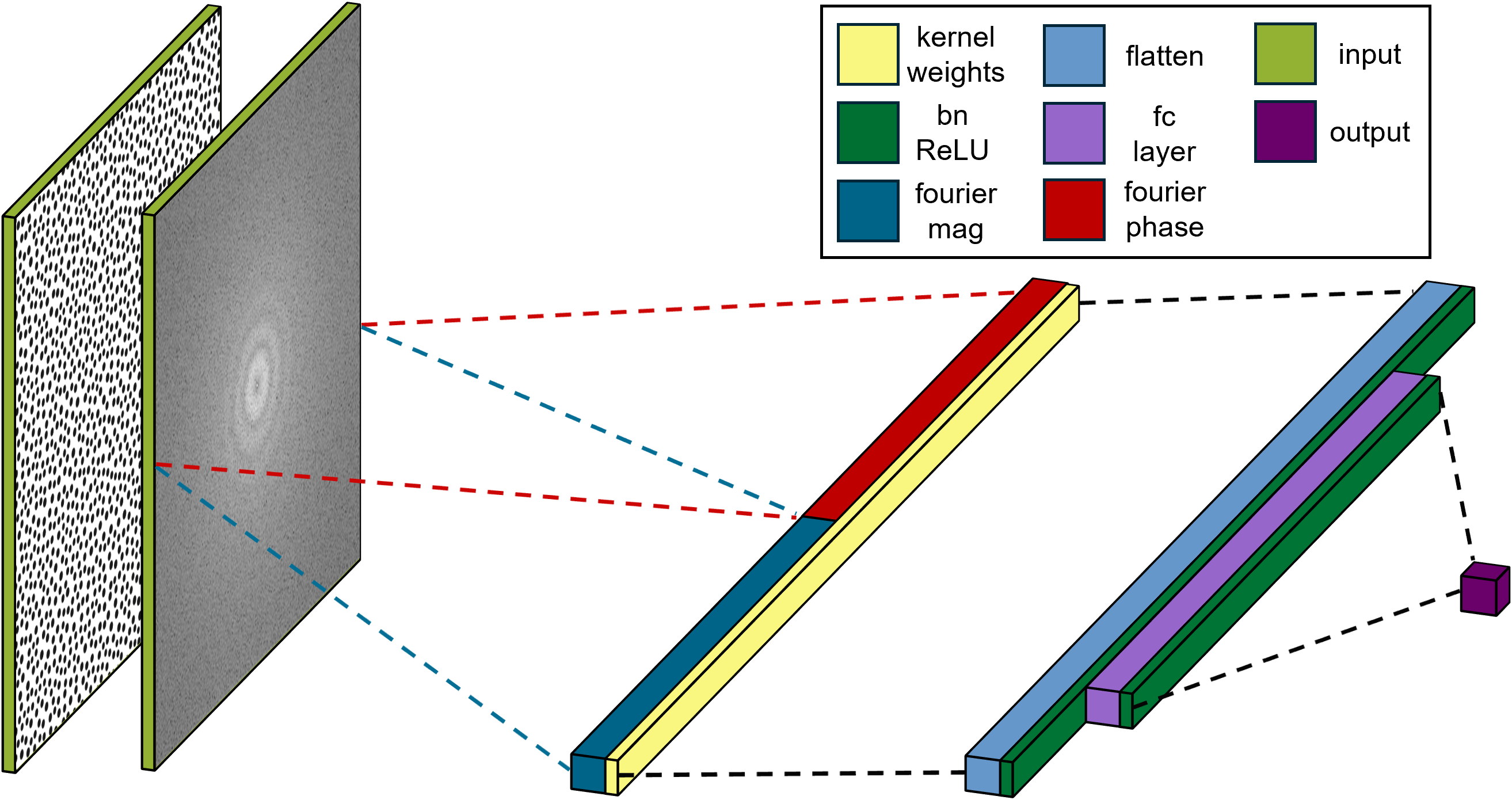}
    \caption{Schematic of the Fourier network architecture: the magnitudes
    (mag) and phases of the Fourier transform are averaged over square
    frequency bands, weighted by a learnable kernel, and passed through
    batch normalization (bn) with ReLU activation to one hidden
    fully-connected (fc) layer.}
    \label{fn-arch}
\end{figure}

The base architecture for the Fourier-informed network structure is
taken from \cite{stuchi_frequency-domain_2024} and shown in
Figure~\ref{fn-arch}. Here, the raw input images are first Fourier
transformed in a preprocessing step and the Fourier images shifted such
that the lowest frequency lies in the center. The magnitudes and phases
are computed from the absolute value and the
angle of each pixel entry, respectively: each is first divided by the
image area, and then the natural logarithm of 1 plus this ratio is
taken.

These are both subsequently grouped into one pixel wide, square
frequency bands around the center using the Chebyshev distance and
further bucketized, that is summed up and averaged over the number of
pixels inside each band, into two vectors, each with a length of half
the image size, in this case 512. The first and last elements of these
vectors correspond to the lowest and highest frequencies, respectively.
Finally, both vectors are concatenated to form one single array of
length 1024 containing magnitudes and phases. A learnable kernel mask of
same size, containing random kernel weights and initialized via Kaiming
uniform~\cite{he_delving_2015}, is multiplied to give each frequency
band a certain trainable weight. As the network prefers adjusting the
vast amount of weights and biases in the fully-connected layer following
the kernel layer, the learning rate is set two orders of magnitude
higher for the kernel weights in order to ensure all weights are learned
equally during training. This vector is further passed to a small
fully-connected network with one hidden layer of 512 neurons. Validation accuracy
improved significantly by adding batch normalization and ReLU activation
both after the kernel multiplication as well as after the
fully-connected layer. In the language of the Introduction, the Fourier
magnitudes provide exactly the second-order statistics that Julesz
identified as the basis of preattentive texture discrimination, but
resolved down to the largest length scales of the image.

\begin{figure}[t]
    \centering
    \subfloat[$\max\delta_R = 40\%$]{%
    \includegraphics[width=0.32\textwidth]{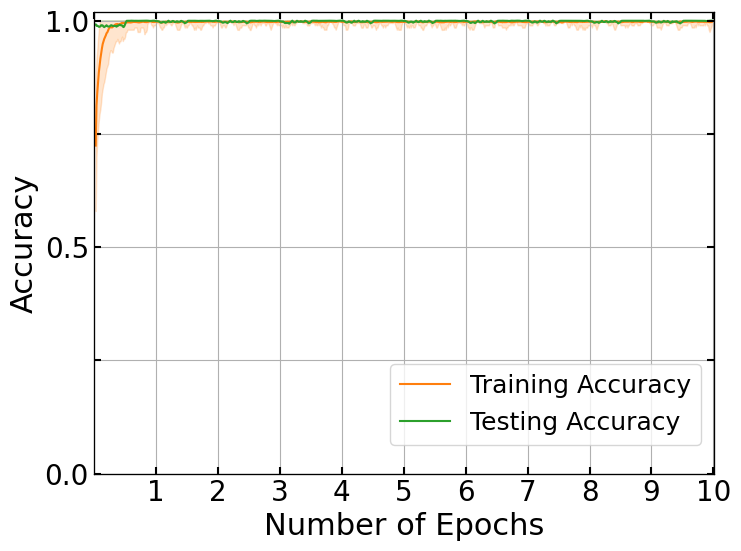}}\hfill
    \subfloat[$\max\delta_R = 20\%$]{%
    \includegraphics[width=0.32\textwidth]{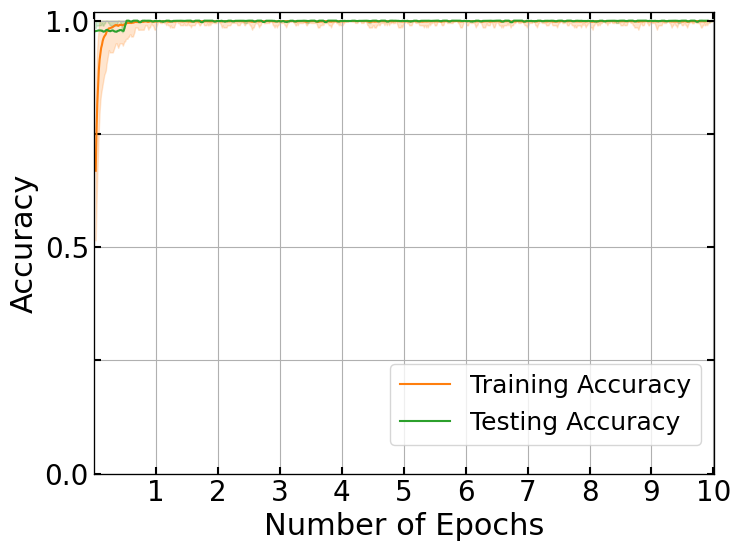}}\hfill
    \subfloat[$\max\delta_R = 10\%$]{%
    \includegraphics[width=0.32\textwidth]{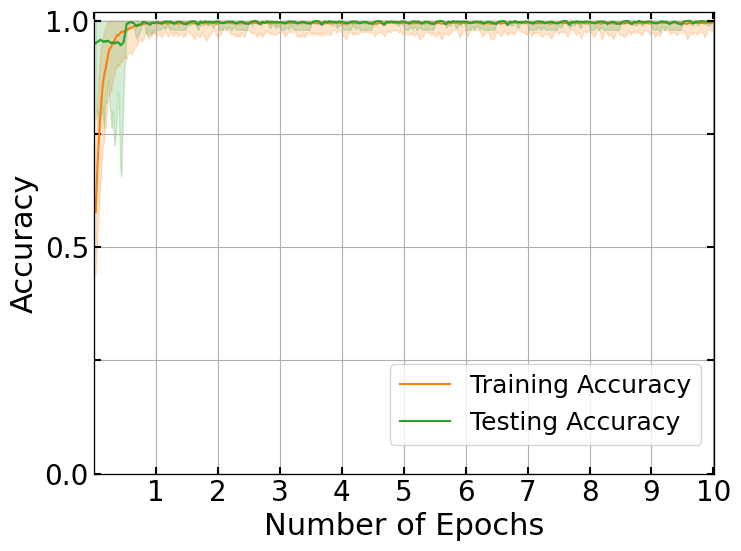}}
    \caption{Training (orange) and testing (green) accuracy of the Fourier
    network with one hidden layer; lines and shaded areas as in
    Figure~\ref{cnn-acc}. Even at 10\%, where the CNN remains at chance
    level, the accuracy is close to 1.}
    \label{fn-acc}
\end{figure}

Increasing the number of hidden fully-connected layers up to three, with [512,
256, 128] neurons, improves the accuracy at $\max\delta_R = 5\%$; at all other radius variations, the two Fourier networks agree within the spread between the training runs; see Table~S2, Supporting Information. Since
hyperuniformity is defined via the spectral density, the Fourier
magnitudes alone suffice for the present task, and we focus on them when
discussing hyperuniformity. The phases are nevertheless always included
as an additional feature for later generalizations. Including them has
no noticeable effect on the accuracy, and the phases alone do not
suffice for reliable predictions. This null result is expected for the
present input: translating the pattern by a vector $\mathbf{a}$ changes
the phase at wave vector $\mathbf{k}$ by $-\mathbf{k}\cdot\mathbf{a}$.
Since the position of the pattern in the periodic box is arbitrary,
phases aggregated over a frequency shell carry essentially no
information about the statistics of the pattern. Higher-order
information is instead contained in translation-invariant combinations
of phases, which we discuss in Section~\ref{sec:outlook}.

The Fourier-transforming front part of the Fourier network structure
consists of only 3,072 parameters. The majority of the weights and
biases originates from the fully-connected layers which contribute
526,337 and 690,945 parameters for the networks
with one and with three hidden layers,
respectively. This adds up to a total of 529,409 and 694,017 parameters
for these two architectures.

A step-by-step analysis of the training procedure with a minimal
architecture of the two smallest frequency's weights and four nodes in
the single fully-connected layer gives insight into and confirms
expected inner working principles of the network. As the batch
normalization makes small values negative, the ReLU activation function
sets these to zero which further propagates through the network and
activates only certain nodes in the last layer, finally determining the
prediction result. In the case of hyperuniformity, this comes down
mostly to the value of the first ten Fourier magnitudes, so the ten
smallest frequencies, which are therefore most relevant for the
prediction decisions. This fact is discovered by the network itself
without being explicitly told to do so, by giving the low wavenumbers a
much higher kernel weight. This behavior is as it should be since
according to Equation~\eqref{eq:hu-fourier} the two classes differ
essentially only below the crossover wavenumber; see
Section~\ref{sec:dataset}. Nevertheless, the internal representation of the
network is richer than a single threshold that separates hyperuniform
from non-hyperuniform samples at the smallest available wavenumbers: its
embedding also resolves the other parameters of the datasets, as
we show below.

Figure~\ref{fn-acc} shows the performance of this lightweight Fourier
network for three different radius variations. The full results
are shown in Figures~S2 and S3 and listed in Tables~S2 and S3,
Supporting Information.
The Fourier network shows almost the
same patterns in its prediction accuracy as the CNN, only that it is
shifted to a lower radius variation limit, down to which it produces
acceptable results. At the previous limit of 10\% even the worst trainings
surpass 95\% accuracy, which is why another two datasets are generated for
radius variations of 5\% and 1\% respectively. While the initialization
dependence again increases for 5\%, for only 1\% radius variations even
the Fourier-informed network breaks down and ceases to learn the correct
classification.

\begin{figure}[t]
    \centering
    \includegraphics[width=0.7\linewidth]{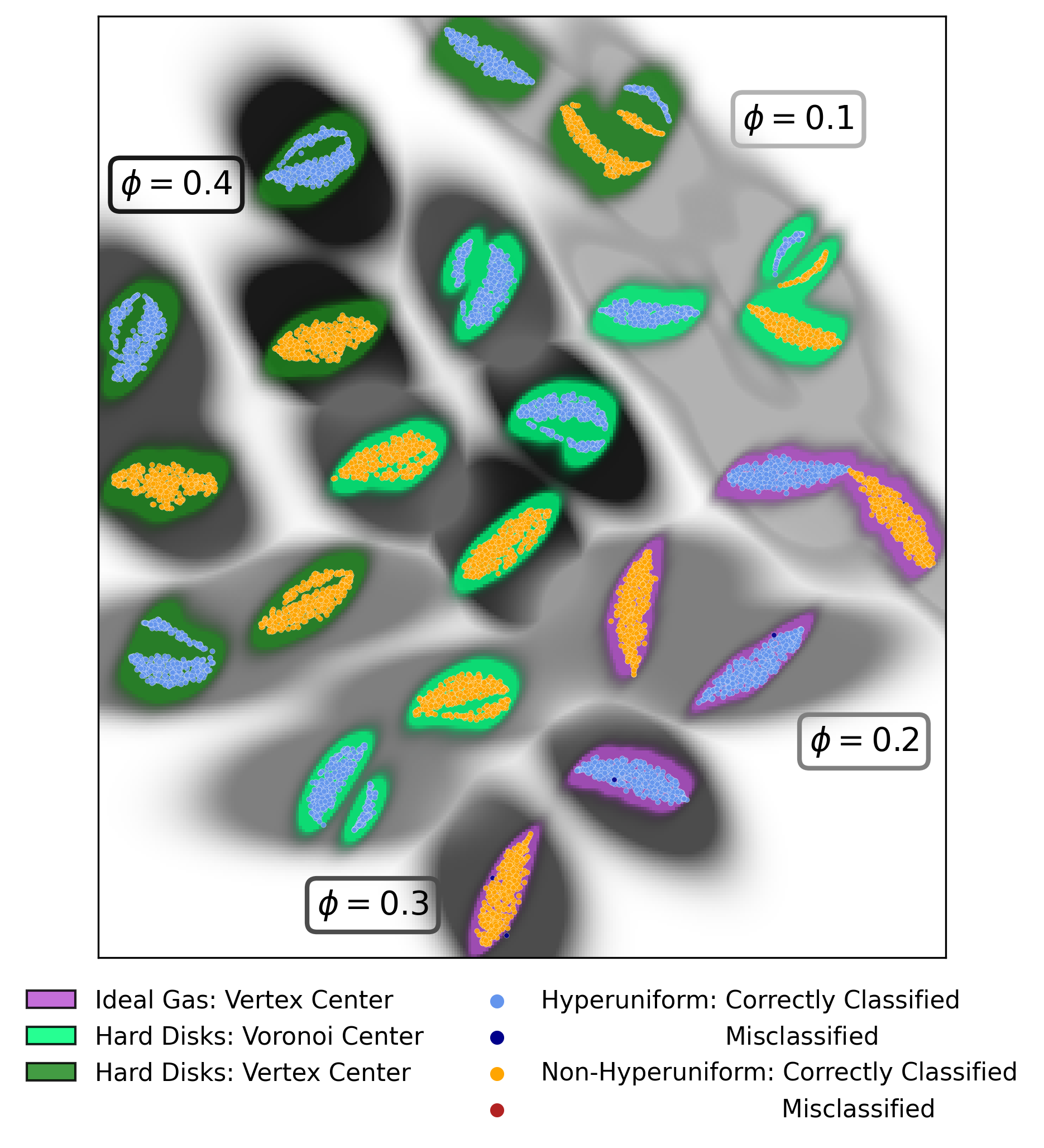}
    \caption{t-SNE embedding of the hidden-layer activations of the Fourier
    network with one hidden layer for $\max\delta_R = 10\%$; colors as in
    Figure~\ref{cnn-tsne}. The hyperuniform and non-hyperuniform samples
    of each dataset form separate clusters, and almost all samples are
    classified correctly.}
    \label{fn-tsne}
\end{figure}

Again we visualize the embedding space of a successfully trained Fourier network
in Figure~\ref{fn-tsne}. The clustering, which was already apparent in
the CNN's t-SNE plots, is even more developed here. It clearly and
correctly separates samples from different datasets into tight clusters,
meaning the Fourier magnitudes contain much more information about the
image properties than previously expected. Surprisingly, we found in a preliminary additional test that these cluster
structures in the embedding space appear already before the
fully-connected layer in the Fourier network, which usually takes over
the reasoning and classification part in a network. This observation opens the
way to investigations regarding multi-label predictions and generative
AI, where a model would be able to create point patterns only by
receiving the desired material or image properties.
Overall, simply choosing a more compatible
representation of the data fit for this specific problem outperforms
more complex network architectures.

\section{Comparative performance analysis} \label{sec:comparison}

\begin{figure}[t]
    \centering
    \includegraphics[width=\linewidth]{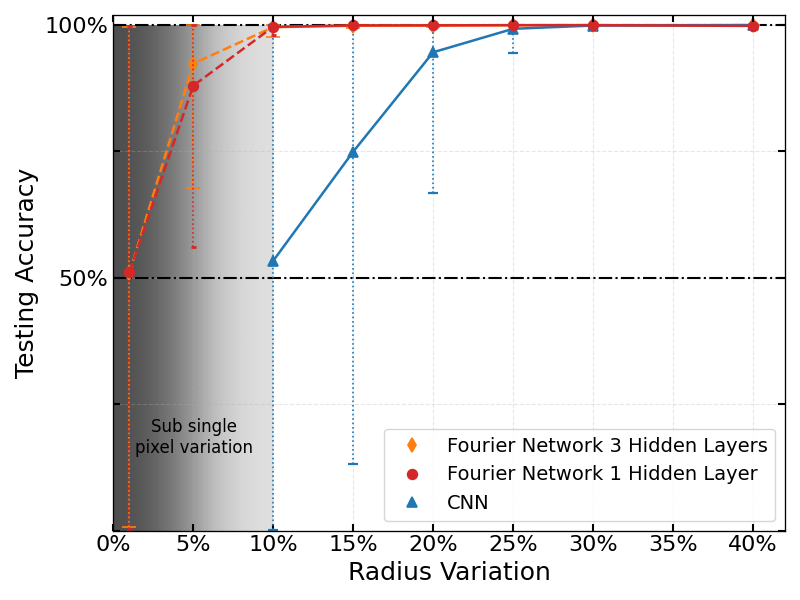}
    \caption{Testing accuracy of the CNN (blue), the
  Fourier network with one hidden layer (red), and the
  Fourier network with three hidden
  layers (orange) as a
  function of the maximal radius variation. Markers show the mean over 100
  independent training runs, error bars the range between the 5th and
  95th percentiles. 
  In the gray region, the radius of a particle of mean size changes
  by less than one pixel.}
    \label{acc}
\end{figure}

Because the images are rendered with antialiasing, changes of a particle
radius far below one pixel are still encoded in the gray values. The
accuracy of our CNN nevertheless starts to degrade already at 20\%
radius variation, where a particle radius changes by up to about two
pixels, and it collapses at 10\%, where the change is at most one pixel
as indicated by the gray region in Figure~\ref{acc}. The CNN becomes
effectively ``blind'' to changes below about one pixel. In contrast, the
Fourier network is not bound by this limit. It still classifies most
samples correctly even at 5\%, where the change is at most half a pixel;
even its failure at 1\% has probably a different origin as we discuss in
the outlook.

The two architectures differ substantially in size. The CNN has roughly
$1$ million trainable parameters, the Fourier network $0.5$ million,
i.e., about half as much. The explicit parameter counts and splits are
listed in \SIcounts. Prediction accuracies of the Fourier network are
nevertheless significantly better, even in edge cases, reaching almost
perfect accuracy at a radius variation of 10\%.

The difference in computational cost is equally stark. On
a node with
AMD EPYC 9354 processors and an NVIDIA H100-94 GPU with 94\,GB of
memory, a single run
with 4000 samples of training and validation of the CNN takes about
30\,min with an average reserved GPU memory of 18\,GiB and a resident
set size (RSS) of 5\,GiB, compared to 15\,min runtime, and on average
1\,GiB reserved GPU and 8\,GiB host memory for the Fourier network.
Moreover, the Fourier network can be trained, including the Fourier
transform as a preprocessing step, on the CPU of a laptop in half an
hour, whereas training the CNN requires a high-performance computing
cluster with CUDA accelerators to reduce the training time to an
acceptable duration. However, the Fourier network needs to do the
preprocessing step also for inference and evaluates the same number of
samples in about 8\,min, while the CNN has a runtime of only 2\,min.

\section{Conclusions and outlook} 
\label{sec:outlook}

Both local and global structural order have a significant effect on the
physical properties of a material, including
hyperuniformity~\cite{torquato_random_2002, torquato_local_2003,
torquato_hyperuniform_2018, florescu_designer_2009, klatt_wave_2022}.
Despite being decisive for material properties, this hidden long-range
order is difficult to detect. Any machine learning method for
classification, detection, prediction, or inverse design of materials
with such properties has to choose suitable AI models that capture the
corresponding features, e.g., in 2D cross-sections or 3D scans of
materials. 

Here we study 2D heterogeneous materials formed by dispersions in a
matrix phase and provide a versatile dataset of hyperuniform and
non-hyperuniform samples with varying degrees of local and global order
and disorder that can be used as a benchmark for future studies. We find
that the CNN can reliably classify samples with strong differences in
their local order, but it fails for samples where these local
differences become weak while the global differences are still
significant; in the cases where it fails, we find indications of
shortcut learning. In contrast, our Fourier networks reliably classify
the samples down to sub-pixel variations. Our t-SNE analysis also
demonstrates their ability  to separate local features like the choice
of cell centers.

In short, we find that for our example: what is hard to spot in real
space, is easy to track down in Fourier space. The universal
approximation theorem~\cite{cybenko_approximation_1989,
hornik_multilayer_1989} guarantees that a sufficiently large network can
represent the required decision function, but not that training with
finite data and resources finds it. Larger and more elaborate CNNs might
shift the point of collapse, but only at a considerably higher
computational cost, whereas the Fourier network achieves higher accuracy
with about half as many parameters.

The failure of the CNN can be understood in terms of its inductive bias,
which works against the present task, as anticipated in the
Introduction. The explicit inductive bias of the architecture, i.e., the
combination of locality, weight sharing, and hierarchical composition
with downsampling, provides data efficiency but restricts
expressiveness. In particular, the pooling geometry determines which
correlations between image regions the network can model efficiently,
and it favors those between neighboring
regions~\cite{cohen_inductive_2017}. This bias is detrimental when the
feature that distinguishes the classes is not local. In addition, an
implicit inductive bias emerges from the interaction of the architecture
with gradient-based training: it favors solutions of low hierarchical
tensor rank, which amounts to a bias toward local dependencies at the
expense of long-range ones~\cite{razin_implicit_2022}. Together, these
biases make the task very hard to learn for a CNN. Razin et
al.~\cite{razin_implicit_2022} counteract the implicit bias with an
explicit regularization that discourages locality. Here, we instead
change the representation: in Fourier space, the long-range density
fluctuations that define hyperuniformity are concentrated in a few
low-wavenumber modes, so that the global feature becomes a local one in
the input of the Fourier network.

The Fourier network has a limit of its own: it fails at 1\% radius
variation; see Figure~\ref{acc}. We attribute this failure to the
strategy that the network learns and not to a lack of information in the
images. A decision on hyperuniformity requires an extrapolation of how
the spectral density scales toward vanishing wavenumber,
$\tilde{\chi}_V(\mathbf{k}) \sim
|\mathbf{k}|^{\alpha}$~\cite{torquato_hyperuniform_2018,
lotz_persistence_2026}. The decision of the network instead appears to
rest on a threshold at the smallest wavenumbers, which cannot hold for
all datasets at once, because the plateau of the non-hyperuniform
samples scales like $\phi^2 (\max\delta_{\phi})^2$, see
Equation~\eqref{eq:plateau}, so that at 1\% radius variation the ranges of the
two classes overlap across the datasets. Learning the scaling itself is
an interesting outlook for future work.

Our study is only one step towards a reliable machine learning detection
of hyperuniformity or related new types of hidden global order among
local disorder. We highlight both the inherent difficulties for standard
AI architectures and, more subtly, the need for suitable
representations. 

We begin here with a CNN for 2D images since it is a classic method,
well established for predicting material properties. It can be easily
compared to the Fourier network with the direct analogy of predictions
from real space versus Fourier space input data. 

A natural extension of our study is to 3D materials, which is
straightforward using 3D CNNs~\cite{cecen_material_2018} and 3D Fourier
transformations for the Fourier networks.
In a preliminary check, a larger CNN did not help: at 10\% radius
variation, ResNet18~\cite{he_deep_2016} did not improve upon our CNN and
also remained at chance level, and
DenseNet121~\cite{huang_densely_2017} exceeded the available 141\,GB of 
GPU memory of an NVIDIA H200, the largest GPU available to us, 
for images of this size.
Another natural next step is therefore
to go beyond CNNs to newer architectures.
A generalization to ViTs will be especially interesting since they attempt
to capture global dependencies via self-attention, but they often
require even more resources and remain equally or more
opaque in their decision-making process.

Further next steps are to test the true capabilities of the model
regarding multi-label prediction as well as the prediction of properties
that differ from those it was trained on. To this end, real space and
frequency space information can be combined into a hybrid Fourier CNN,
including spectral pooling, frequency filtering and cross-scale feature
fusion with alternative residual
architectures~\cite{rippel_spectral_2015, pratt_fcnn_2017,
chi_fast_2020}. Here, Fourier-transformed images are fed as CNN input,
either as raw grayscale images or tensors containing complex values in
order to provide the network with Fourier information in addition to the
untransformed point pattern images.

Our results highlight the interplay of domain knowledge, inductive bias,
and the long-range nature of the underlying physical question. Neural
networks with effectively local receptive
fields~\cite{luo_understanding_2016, araujo_computing_2019} can
nevertheless capture long-range effects when their input is transformed
into Fourier space: every input feature of the Fourier network depends
on the entire image, so that its receptive field is global by
construction. While this work was being completed, Gu et al.\ introduced
a Vision Transformer for Fourier-space data, which tokenizes the Fourier
transform on a polar grid with amplitude and phase
channels~\cite{gu_nuvit_2026}. Among other benchmarks, they classify the
symmetries of randomly perturbed lattices, all of which are
hyperuniform, to test their architecture on spectra that rise with
frequency. Their work thus develops a general architecture for
Fourier-space data, whereas we address the distinction between
hyperuniform and non-hyperuniform structures, the failure of real-space
convolution at this task, and the interpretability of the learned
spectral features. The two approaches are complementary: combining such
a transformer with the physically interpretable spectral features
studied here is a promising direction for future research.

More generally, learning from finite data requires an inductive
bias~\cite{mitchell_need_nodate, wolpert_no_1997, wolpert_bias_1997},
and no bias is advantageous for all problems~\cite{wolpert_lack_1996}.
Domain knowledge can guide the deliberate choice of this bias, as the
definition of hyperuniformity in Fourier space did here. The same
strategy may help to detect and exploit long-range features in
sequence-processing models, where Fourier-based token
mixing~\cite{lee-thorp_fnet_2022} and convolutions for long
sequences~\cite{gu_efficiently_2022} computed via fast Fourier
transforms~\cite{press_numerical_1992} are already in use. Methods that
emphasize long scales, such as slow feature
analysis~\cite{wiskott_slow_2002} or the variance-scaling analysis
underlying hyperuniformity, could then serve as diagnostics of whether
such models capture long-range dependencies.

Topological data analysis offers a complementary description of
structure across scales: persistent homology~\cite{robins_towards_1999,
edelsbrunner_topological_2002} records at which scales topological
features, such as connected components and holes, appear and disappear,
and it can be computed directly from grayscale
images~\cite{robins_theory_2011}. It has been used to relate
hyperuniformity to the distribution of local structures in point
patterns~\cite{salvalaglio_persistent_2024} and scalar
fields~\cite{milor_topological_2026}. Features derived from the
resulting persistence diagrams have already been used to train machine
learning algorithms that recognize the local structures typical of
hyperuniform and non-hyperuniform point
patterns~\cite{milor_inferring_2025}.

Since hyperuniformity is defined via the spectral density, the Fourier
magnitudes suffice for the present task. The spectral density encodes
the two-point correlations of the medium, which fully characterize, for
example, Gaussian random fields. Many physical properties, however,
depend on both hyperuniformity and higher-order correlations, for
example, photonic band gaps~\cite{florescu_designer_2009,
klatt_wave_2022}. This higher-order information is encoded in the
Fourier phases, which is why we include them as an additional feature.

The phases also connect back to texture perception: Julesz's conjecture
was eventually refuted by textures that share their second-order
statistics but are nevertheless discriminated
preattentively~\cite{julesz_textons_1981}. Since such textures have the
same power spectrum, they differ only in higher-order statistics, i.e.,
in their Fourier phases. To exploit this information, the phases must be
processed in a translation-invariant form, e.g., via the
bispectrum~\cite{nikias_signal_1993}, since phases aggregated over
frequency shells carry no information about the statistics of the
pattern; see Section~\ref{sec:fourier}. A Fourier network with such
phase features could then distinguish hyperuniform structures that share
their spectral density but differ in their physical properties, as
another possible step from detecting hyperuniformity to predicting the
properties of hyperuniform materials.

\subsection*{Acknowledgments}
We thank Benedikt Franke and Chris Reinke for helpful discussions. This
work was supported by the Initiative and Networking Fund of the
Helmholtz Association under the call Helmholtz Young Investigator Groups
(VH-NG-19-34, DataMat), as well as by the Deutsche
Forschungsgemeinschaft (DFG, German Research Foundation) through the SPP
2265, under grant number KL 3391/2-2. This work is also supported by the
Helmholtz Association Initiative and Networking Fund on the HAICORE@KIT
partition. The authors gratefully acknowledge the scientific support and
HPC resources provided by the German Aerospace Center (DLR). The HPC
system CARO is partially funded by ``Ministry of Science and Culture of
Lower Saxony'' and ``Federal Ministry of Research, Technology and Space''.

\subsection*{Use of AI Tools}

During the preparation of this manuscript, the authors used AI-based tools
for proofreading, for suggestions to improve and extend the text, and for
literature searches; the authors revised all suggested text over several
iterations and checked all suggested references against the original
publications. In addition, an AI assistant was used as a programming aid
during the development of the data-generation and training pipelines. The
authors reviewed, edited, tested, and verified all suggestions and take full
responsibility for the content of this work; the conclusions and all final
decisions are their own.

\subsection*{Conflicts of Interest}

The authors declare no conflicts of interest.

\subsection*{Data Availability Statement}

Code and data underlying this study will be made openly available 
upon publication so that the results can be independently reproduced.

\subsection*{Supporting Information}

Additional supporting information is available online.

\end{document}